\documentclass[10pt,twocolumn,letterpaper]{article}
\usepackage[margin=0.75in,columnsep=0.3in]{geometry}
\usepackage[sc]{mathpazo}
\usepackage{helvet}
\usepackage{courier}
\usepackage[hyphens]{url}
\usepackage{graphicx}
\usepackage{natbib}
\usepackage{amsmath,amssymb,amsthm}
\usepackage{booktabs}
\usepackage{float}
\usepackage{array}
\usepackage{algorithm}
\usepackage{algorithmic}
\usepackage[hidelinks]{hyperref}
\hypersetup{pdftitle={Plan Length Is Not Difficulty: Matched Planning Tasks and Weisfeiler-Leman Limits for Learned Heuristics},pdfauthor={Vedant Khandelwal, Amit Sheth}}
\usepackage{xcolor}
\setcitestyle{authoryear,round}
\usepackage[most]{tcolorbox}
\usepackage{sectsty}
\usepackage{caption}
\definecolor{headink}{HTML}{23405E}
\definecolor{defbg}{HTML}{EEF3F9}\definecolor{defrule}{HTML}{8AA9CC}
\definecolor{propbg}{HTML}{F0F6EE}\definecolor{proprule}{HTML}{93B58A}
\definecolor{obsbg}{HTML}{FBF5EC}\definecolor{obsrule}{HTML}{D2B07A}
\definecolor{absbg}{HTML}{F4F6F9}
\allsectionsfont{\color{headink}}
\newtheoremstyle{paper}{0pt}{0pt}{\itshape}{}{\bfseries\color{headink}}{.}{0.5em}{}
\theoremstyle{paper}
\tcbset{paperbox/.style={enhanced,breakable,sharp corners,frame hidden,boxrule=0pt,
  left=5pt,right=5pt,top=3pt,bottom=3pt,before skip=7pt,after skip=7pt,parbox=false}}
\newtheorem{definition}{Definition}
\newtheorem{proposition}{Proposition}
\newtheorem{observation}{Observation}
\tcolorboxenvironment{definition}{paperbox,colback=defbg,borderline west={1.6pt}{0pt}{defrule}}
\tcolorboxenvironment{proposition}{paperbox,colback=propbg,borderline west={1.6pt}{0pt}{proprule}}
\tcolorboxenvironment{observation}{paperbox,colback=obsbg,borderline west={1.6pt}{0pt}{obsrule}}

\newcommand{\sys}{\textsc{Trident}}
\newcommand{\task}{\Pi}

\newcommand{\acts}{\mathcal{A}}

\newcommand{\init}{I}
\newcommand{\goal}{G}
\newcommand{\hstar}{h^{*}}
\newcommand{\vstar}{V^{*}}
\newcommand{\kwl}[1]{#1\text{-WL}}
\newcommand{\kfwl}[1]{#1\text{-FWL}}
\newcommand{\cfi}{\mathrm{CFI}}
\newcommand{\coup}{\kappa}          %
\newcommand{\lb}{\mathit{lb}}       %

\newcommand{\BinaryExtend}{112}
\newcommand{\BinaryFF}{7}
\newcommand{\BinaryLama}{8}

\newcommand{\Decisions}{8}
\newcommand{\DiffPlant}{50}
\newcommand{\DivBoth}{30}
\newcommand{\DivDecomp}{20}
\newcommand{\DivOne}{36}
\newcommand{\FFOptC}{16}
\newcommand{\FFOptH}{1}
\newcommand{\HardLama}{22}
\newcommand{\LamaOptC}{16}
\newcommand{\LamaOptH}{2}
\newcommand{\PAgree}{450}
\newcommand{\PCert}{583}
\newcommand{\PValid}{991}
\newcommand{\PruneDec}{38.19}

\newcommand{\PruneFour}{14}
\newcommand{\PruneHard}{4.96}
\newcommand{\PruneTie}{76}
\newcommand{\PruneUp}{19}
\newcommand{\TernaryExtend}{32}
\newcommand{\TernaryFF}{3}
\newcommand{\TernaryLama}{3}

\makeatletter
\let\tableinput\@@input
\makeatother

\title{Plan Length Is Not Difficulty:\\ Matched Planning Tasks and Weisfeiler--Leman Limits\\ for Learned Heuristics}
\author{Vedant Khandelwal$^{1}$ \qquad Amit Sheth$^{1,2}$\\[4pt]
\normalsize $^{1}$AI Institute, University of South Carolina, Columbia, SC, USA \qquad $^{2}$IAIRO, India\\[2pt]
\normalsize\texttt{vedant@email.sc.edu}}
\date{}

\begin{document}
\makeatletter
\twocolumn[{%
  \@maketitle
  \begin{center}
  \begin{tcolorbox}[enhanced,width=0.88\textwidth,sharp corners,frame hidden,colback=absbg,
    borderline north={0.8pt}{0pt}{headink},borderline south={0.8pt}{0pt}{headink},left=8pt,right=8pt,top=6pt,bottom=6pt]
  \small\noindent{\bfseries\color{headink}Abstract.} Planners are compared by coverage, but a drop in coverage does not show whether tasks have longer plans, need more search, or exceed what a learned heuristic's input can distinguish. We present \sys{}, a generator of classical planning tasks that separates these causes. Its matched groups pair a hard task with two controls that share its objects, ground action names, initial state, goal and optimal plan length. The tasks of a group differ only in which goal conditions each choice achieves. \sys{} certifies this length without search, by matching a replayed planted plan with a lower bound from disjoint action landmarks. Within 10 seconds, Fast Downward's LAMA-first and Lazy FF (lazy greedy search with FF) solve all 96 compatible controls, in which every combination of choices reaches the goal, but only 22 and 23 of the 96 hard tasks. A 300-second budget adds no hard task for LAMA-first and three for Lazy FF. The gap recurs on 96 new groups, under reordered and renamed task files, and for the SAT planner Madagascar, which solves all compatible controls and half the hard tasks. The hard tasks have many dead ends that delete-relaxation heuristics cannot recognize. Only A$^*$ with LM-cut and stubborn sets solves clearly more tasks in controls where these dead ends are recognizable. For learned heuristics, we show that for every $k\ge2$ one fixed STRIPS domain has an instance with two reachable states whose optimal plan lengths differ by one. Under two published graph encodings, the folklore $k$-dimensional Weisfeiler--Leman test does not separate these states, and dimension $k+1$ does. On generated sets with exact optimal costs, plan length tracks search effort within two of the generators and within each pair of source domains, but much less when the two pairs of the matched groups, or the three tasks of each group, are pooled. Sample tasks, their certificates and all run records are public.

  \end{tcolorbox}
  \end{center}
  \vspace{1.5em}
}]
\makeatother

\section{Introduction}
\label{sec:intro}

Consider two planning tasks that combine the Blocks and Satellite domains. In both, the planner stacks several blocks, choosing for each block which of two table blocks to place it on, and points each satellite at one of two targets. Additional goal conditions, which we call \emph{demands}, link these choices. Each demand is met when some of the blocks and satellites take particular choices. The two tasks have the same objects, action names, initial state and goal, and both have a shortest plan of 24 steps. In the first task, every combination of choices meets every demand. In the second, the choice made for a block can rule out a target for a satellite, so an early stack can make the goal unreachable. Such a state can still look solvable to a heuristic that ignores delete effects, because each unmet demand, checked on its own, can still be met. We ask how much more search the second task needs than the first.

Learned heuristics face a further limit. A heuristic that predicts the remaining plan length must give different values to states with different optimal plan lengths, and in some domains even a heuristic that is off by a small additive constant makes A$^*$ expand exponentially many states \citep{helmert2008almost}. Many learned heuristics see a state only through a graph encoding of the state and its goal. Two states with different optimal plan lengths can receive encodings that such a heuristic cannot distinguish, even in tasks small enough to enumerate \citep{drexler2024symmetries}. This paper therefore asks two questions. How does search effort vary among tasks with the same optimal plan length? When can a heuristic that sees only a graph encoding recover that length?

Existing ways of scaling benchmarks change several properties of the tasks at once, so a drop in coverage does not show which property caused it. Increasing a size parameter of an IPC generator \citep{seipp2022generators} can increase plan length, branching factor and the size of the encoded graph together, and Autoscale \citep{torralba2021autoscale} calibrates how hard a set is without saying why. \citet{hoffmann2007structure} compare instances at a common optimal plan length, but the compared tasks still differ in their objects, initial states and goals. For learned heuristics, \citet{chen2024return} give tasks whose encodings color refinement does not separate, with optimal costs $\infty$ and 2, and \citet{drexler2024symmetries} found no such pair for the stronger folklore 2-dimensional Weisfeiler--Leman test in their sample of benchmark domains. Neither gives two reachable states with finite, different optimal plan lengths that a test of dimension 2 or higher does not separate.

\begin{figure*}[t]
\centering
\includegraphics[width=\textwidth]{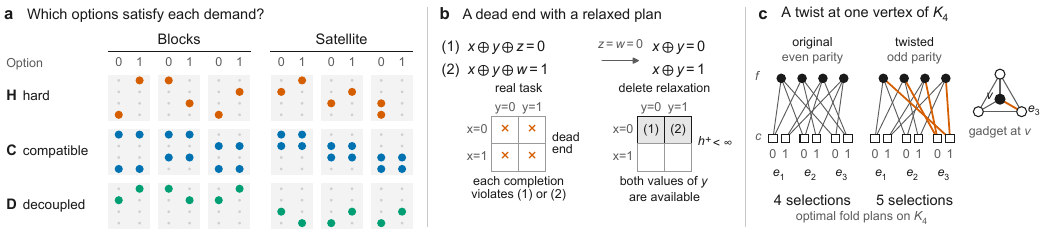}
\caption{(a)~Which options satisfy which demand (Section~\ref{sec:hardness}), shown schematically for six units, three from each of two parent domains. Each column pair shows the two options (0 and 1) of a unit, each row is a demand, and a large dot marks an option that achieves the demand. In the hard task (H), one option of each unit in a demand achieves it. In the compatible control (C), both options do, so every allocation reaches the goal. In the decoupled control (D), each demand involves units of only one parent. (b)~A dead end with a relaxed plan (Proposition~\ref{prop:prefix}). After a prefix commits $z=w=0$, the parity equations (1) and (2) require $x\oplus y=0$ and $x\oplus y=1$, so no completion reaches the goal, but the delete relaxation can apply both options of $y$ and meet both equations, so $h^+<\infty$. (c)~One vertex $v$ of the CFI task on $K_4$ (Section~\ref{sec:expressivity}). Its four facilities are the even subsets $S$ of its incident edges, and on each incident edge $e$ a facility is adjacent to the customer $c_{e,1}$ if $e\in S$ and to $c_{e,0}$ otherwise. Twisting $e_3$ swaps its two customers at this vertex, which leaves local degrees unchanged but raises the optimal plan length in the fold domain from four to five facility selections.}
\label{fig:construction}
\end{figure*}

We build these comparisons into \sys{}, a generator of classical planning tasks that extends PDDLFuse \citep{khandelwal2025pddlfuse}. PDDLFuse fuses existing PDDL domains and randomly edits their actions, but it does not certify optimal plan lengths, does not test whether a fused task needs both of its source domains, which we call its \emph{parent domains}, and builds no controls. \sys{} adds all three, and the construction of reachable states that Weisfeiler--Leman (WL) tests do not separate (Figure~\ref{fig:construction}).

Section~\ref{sec:hardness} builds the \emph{matched groups}. Each task in a group makes $n$ binary choices, called \emph{units}, half of them in each parent domain. In the \emph{hard task}, a demand is met only by particular choices. In the \emph{compatible control}, every combination of choices meets every demand, and the \emph{decoupled control} keeps every demand inside one parent domain. The three tasks share their objects, initial state, goal and optimal plan length, which we certify without search. Within 10\,s, the greedy Fast Downward configurations LAMA-first \citep{richter2010lama} and lazy greedy search with the FF heuristic \citep{hoffmann2001ff}, which we call Lazy FF, solved all 96 compatible controls but only \HardLama{} and 23 of the 96 hard tasks. The gap persisted at 300\,s, on 96 new groups, under reordered and renamed task files, and for the SAT-based planner Madagascar \citep{rintanen2012planning,rintanen2014madagascar}, which shares no code with Fast Downward.

The hard tasks contain dead ends that heuristics based on the delete relaxation cannot recognize, because the relaxation can apply both choices of a unit that is not yet committed. For parity demands we count these dead ends exactly. In the parity groups the decoupled control has exactly the plans of the hard task, but there these dead ends are recognizable. Only A$^*$ with LM-cut \citep{helmert2009lmcut} and atom-centric strong stubborn-set pruning (SSS) \citep{roger2020atom} solved clearly more decoupled controls than hard tasks. The greedy configurations did not, so these dead ends do not explain their difficulty.

Section~\ref{sec:expressivity} turns the graphs of \citet{cai1992optimal}, which WL tests of bounded dimension do not separate, into planning tasks. For every $k\ge 2$, one fixed STRIPS domain has an instance with two reachable states whose optimal plan lengths differ by one and which the folklore $k$-dimensional WL test $\kfwl{k}$ does not separate under two published encodings, the Instance Learning Graph \citep{chen2024return} and the object graph \citep{drexler2024symmetries}. The test $\kfwl{(k+1)}$ separates them. A heuristic that sees only the $\kfwl{k}$ colors of either encoding therefore predicts the optimal plan length of at least one of the two states wrongly.

Section~\ref{sec:experiments} also asks whether optimal plan length predicts search effort across generated sets. It does within single generators and within each parent pair, but much less when sets are pooled, and the tasks of a matched group, which share their optimal length, differ widely in effort.
Sample tasks with their certificates and all run records are public (Section~\ref{sec:experiments}).

\section{Background}
\label{sec:background}

A PDDL domain declares predicates and action schemas, and a problem adds objects, an initial state and a goal \citep{fikes1971strips,mcdermott1998pddl}. Grounding yields a task $\task=\langle F,\acts,\init,\goal,\mathit{cost}\rangle$ with facts $F$, states $s\subseteq F$, initial state $\init$, a goal $\goal$ given as a set of literals, and actions $a\in\acts$. Each action has a precondition $\mathit{pre}(a)$, which is a set of literals, add and delete sets, and a cost $\mathit{cost}(a)\in\mathbb{N}_0$. Without action costs, every action costs 1. A plan for $s$ is an applicable action sequence from $s$ to a state satisfying $\goal$. The optimal cost $\hstar(s)$ and the optimal plan length $\vstar(s)$ are the minimum cost and the minimum length of such a plan, and both are infinite if no plan exists. They coincide under unit costs. For a task we write $\vstar(\task)$ for $\vstar(\init)$.

\paragraph{Dead ends and the delete relaxation.}
A state $s$ is a \emph{dead end} if no plan exists for $s$. The \emph{delete relaxation} of a task ignores all delete effects, so a fact stays true once it has been added. We write $h^+(s)$ for the optimal plan cost from $s$ in the delete relaxation, which is infinite when the relaxation cannot reach the goal. The heuristics $h^{\max}$ and $h^{\mathrm{add}}$ \citep{bonet2001planning} and $h^{\mathrm{FF}}$ \citep{hoffmann2001ff} are infinite exactly when $h^+$ is. LM-cut \citep{helmert2009lmcut} first computes $h^{\max}$, and Fast Downward's implementation returns infinity exactly when $h^{\max}$ is infinite, so LM-cut too is infinite exactly when $h^+$ is. We call a dead end from which the relaxation reaches the goal a \emph{dead end with a relaxed plan}. All four heuristics give such a state a finite value. A \emph{disjunctive action landmark} \citep{helmert2009lmcut} is a set of actions such that every plan contains at least one of them. If several disjunctive action landmarks are pairwise disjoint, every plan contains at least one action from each of them, and so at least as many actions as there are landmarks.

\paragraph{Graph encodings and Weisfeiler--Leman tests.}
We study methods that represent a state through a graph $H=(V,E,\mathit{col})$ with vertex colors and labeled directed edges $(u,v,\ell)$ (Section~\ref{sec:expressivity}). The WL algorithms refine colors of vertices or of vertex tuples round by round.

\begin{definition}[Color refinement]\label{def:wl}
$\kwl{1}$ sets $c^0(v)=\mathit{col}(v)$ and $c^{t+1}(v)=\bigl(c^t(v),\{\!\{(\ell,c^t(u)):(v,u,\ell)\in E\}\!\},\{\!\{(\ell,c^t(u)):(u,v,\ell)\in E\}\!\}\bigr)$.
\end{definition}

\begin{definition}[Folklore WL]\label{def:fwl}
For $k\ge 2$, $\kfwl{k}$ colors tuples $\bar v\in V^k$, initially by atomic type (entry colors, equalities and edge labels between entries), and sets $c^{t+1}(\bar v)=\bigl(c^t(\bar v),\{\!\{(c^t(\bar v[w/1]),\dots,c^t(\bar v[w/k])):w\in V\}\!\}\bigr)$, where $\bar v[w/i]$ replaces entry $i$ by $w$.
\end{definition}

\noindent We call $\kwl{1}$ and $\kfwl{k}$ \emph{tests}, and $k$ the \emph{dimension} of $\kfwl{k}$. To compare two graphs, we run a test on both at once with shared color names, so that a color means the same in both graphs. The test \emph{separates} the graphs if, in some round, some color occurs a different number of times in the two graphs. Otherwise the graphs are \emph{equal} under the test. For every $k$, the Cai--F\"urer--Immerman (CFI) construction yields non-isomorphic graphs that $\kfwl{k}$ does not separate \citep{cai1992optimal}. Because this result is stated for simple undirected graphs, it does not cover the labeled directed graphs of the encodings. Our proofs therefore apply the update rules above to these graphs directly. Message-passing graph neural networks are bounded by $\kwl{1}$ \citep{xu2019powerful,morris2019wl}, and graph kernels and learned planning heuristics use WL colors as features \citep{shervashidze2011wl,chen2024return}.

\begin{definition}[{V-conflict, \citealp[Def.~13]{drexler2024symmetries}}]\label{def:vconflict}
Fix a domain, a graph encoding and a test $X$. Two reachable states $s$ and $s'$, possibly of different instances of the domain, form a \emph{V-conflict} under $X$ if $X$ does not separate their encodings and $\vstar(s)\ne\vstar(s')$.
\end{definition}

\noindent A model whose output depends on a state only through the color histogram that $X$ computes at convergence gives $s$ and $s'$ the same output. It therefore predicts the optimal plan length of at least one of them wrongly.

\section{Matched Groups}\label{sec:hardness}

This section builds groups of three tasks that share their objects, initial state, goal and certified optimal plan length but differ in how the planner's choices interact (Table~\ref{tab:variants}). Appendix~\ref{app:hardness-details} gives further details.

\paragraph{Units and options.}
Each task combines two \emph{parent domains} $p_A$ and $p_B$. For each parent, an \emph{adapter}, which is hand-written code for that domain, builds a problem with a given number of \emph{units}. A unit $u$ is one binary choice between two \emph{options} $O_u^0$ and $O_u^1$, which are disjoint sets of ground actions. Its \emph{requirements} are sets of facts such that every action of either option has a positive precondition in each of them. In Blocks, for example, a unit chooses on which of two table blocks to stack a given block, and its one requirement is that the hand holds that block. A \emph{unit plan} achieves each requirement with one action and then applies one option action, so it has $\delta_p$ steps for a unit of parent $p$, from $\delta_p=2$ for Blocks to $\delta_p=4$ for Satellite. Applying an option action of $u$ \emph{commits} $u$. We evaluate Blocks with Satellite and Blocks with Gripper (Appendix~\ref{app:adapters}).

\paragraph{Fusion and demands.}
A group is specified by its two parents, a number $n\ge 4$ of units, a demand type and a seed. The first $n_A=\lfloor n/2\rfloor$ units belong to $p_A$ and the other $n_B=n-n_A$ to $p_B$. We fuse the two adapter problems by renaming shared symbols and taking their union, ground the result with Fast Downward's translator \citep{helmert2006fd,helmert2009concise}, and write each ground action as a parameter-free PDDL action. The seed fixes a \emph{planted allocation} $x^*\in\{0,1\}^n$, which assigns an option to every unit, and \emph{demands} $C_1,\dots,C_m$, which are clauses over literals $(u,b)$ that $x^*$ satisfies. Each action in $O_u^b$ gains the precondition $\mathit{free}_u$, which holds initially, and the effects $\neg\mathit{free}_u$, $\mathit{done}_u$, and $\mathit{dem}_j$ for every $j$ with $(u,b)\in C_j$. All facts $\mathit{done}_u$ and $\mathit{dem}_j$ join the goal. Since no action adds $\mathit{free}_u$, a plan commits each unit exactly once, and the allocation it commits must satisfy every demand. The \emph{canonical plan} $\pi(x)$ of an allocation $x$ runs the unit plans in unit order, so the units of $p_A$ come first, and $\pi(x^*)$ is the \emph{planted plan}. A demand is \emph{cross-parent} if it contains units of both parents.

\paragraph{Demand types.}
\emph{Parity} demands encode $n$ equations $x_a\oplus x_b\oplus x_c=r$ over three units each, with every unit in three equations. Each equation becomes four demands, one clause for each assignment of the wrong parity, so $m=4n$. The equations have rank $n$ over $\mathbb{F}_2$, so $x^*$ is the only satisfying allocation, and Gaussian elimination solves such a system in polynomial time. \emph{Not-all-equal (NAE)} demands encode $2n$ constraints on three units, each requiring at least one true and one false literal. \emph{Planted 3-SAT} demands are $\mathrm{round}(4.26\,n)$ clauses on three units that $x^*$ satisfies, near the threshold of uniform random 3-SAT \citep{crawford1996crossover}; planting a solution can make such instances easy \citep{achlioptas2005hiding}. Appendix~\ref{app:demands} gives the clause encodings.

\begin{table}[t]
\centering\footnotesize
\setlength{\tabcolsep}{3pt}
\begin{tabular}{@{}lll@{}}
\toprule
Variant & $O_u^b$ adds $\mathit{dem}_j$ iff & Removes \\
\midrule
hard       & $(u,b)\in C_j$     & nothing \\
compatible & $u$ occurs in $C_j$ & the restriction on allocations \\
decoupled  & $(u,b)\in C'_j$    & cross-parent demands \\
\bottomrule
\end{tabular}
\caption{The three variants of a matched group. All three have the same objects, facts, ground action names, initial state, goal and certified optimal plan length. In every variant, an option action of unit $u$ requires and deletes $\mathit{free}_u$ and adds $\mathit{done}_u$. The variants differ only in which demand facts $\mathit{dem}_j$ it adds (middle column). The last column states what each control removes relative to the hard task. In the compatible control every allocation meets every demand. The decoupled control replaces $C$ by $C'$, a fresh demand set of the same type and size, planted on the same $x^*$, with no cross-parent demand.}
\label{tab:variants}
\end{table}

\paragraph{Variants.}
In the \emph{hard task}, an option action of $u$ adds $\mathit{dem}_j$ exactly when its literal $(u,b)$ occurs in $C_j$. In the \emph{compatible control}, both options of $u$ add every demand that mentions $u$, so all $2^n$ allocations admit a canonical plan that reaches the goal. The \emph{decoupled control}, built for $n\ge 8$, replaces $C$ by a fresh demand set $C'$ of the same type and size, planted on the same $x^*$, with no cross-parent demand. Decoupling may change the number of satisfying allocations, except for parity, where $x^*$ remains the only one. We discard a group if its hard task fails the certificate check described below.

\paragraph{A mechanism for search effort.}
In both evaluated parent pairs all preconditions and goals are positive. Consider a prefix of a canonical plan that has committed some units. If no satisfying allocation agrees with the committed options, the state is a dead end. If, in addition, every unmet demand contains a literal on an uncommitted unit, the delete relaxation still reaches the goal, because it can apply the unit plans for both options of every uncommitted unit. The state is then a dead end with a relaxed plan (Section~\ref{sec:background}), which heuristics based on relaxed reachability do not recognize \citep{hoffmann2005where}. Figure~\ref{fig:construction}(b) shows a small example, which Appendix~\ref{app:worked} works through. In the compatible control, every canonical prefix can be completed to a plan. For parity demands we can count these dead ends exactly. We call a prefix \emph{open} if it meets every demand whose units are all committed. A \emph{half-prefix} is a canonical prefix that commits exactly the $n_A$ units of $p_A$.

\begin{proposition}[Dead ends with a relaxed plan]\label{prop:prefix}
Let a hard parity task have the parents $p_A=\text{Blocks}$ and $p_B\in\{\text{Satellite},\text{Gripper}\}$, and let $e_A$ be the number of its equations that involve Blocks units only. The half-prefixes reach $2^{n_A}$ distinct states, one for each allocation of the Blocks units. Exactly $2^{n_A-e_A}$ half-prefixes are open, and all but one of them are dead ends with a relaxed plan. In its decoupled control, $n_A$ equations involve Blocks units only, so exactly one half-prefix is open, it extends to a plan, and no half-prefix is a dead end with a relaxed plan. In both tasks, $h^+$ is infinite in every half-prefix that is not open.
\end{proposition}

\noindent Appendix~\ref{app:hardness-proofs} gives the proof. The number of such dead ends can be exponential in $n$: a cyclic arrangement of the equations gives $2^{n/2}-1$ of them in one hard task, while its decoupled control has none (Appendix~\ref{app:hardness-details}). In the hard tasks of the 32 evaluated parity groups, whose equations are drawn at random, 4,672 of the 10,880 half-prefixes are open and 32 of them extend to a plan.

\paragraph{Certificates.}
We certify the optimal plan length of every task in a group with a lower bound that a checker computes from the written PDDL files without search.

\begin{proposition}[Landmark-forest bound]\label{prop:lb}
Let $\task$ be a ground task with unit costs, and let $R$ be a forest of pairwise disjoint, nonempty fact sets such that (a)~every root is $\{g\}$ for a positive goal fact $g$, (b)~no fact of $\bigcup R$ holds in $\init$, (c)~no action adds facts of two members of $R$, and (d)~every action adding a fact of $r\in R$ has, for each child $r'$ of $r$, a positive precondition in $r'$. Then every plan has at least $\lb=|R|$ steps.
\end{proposition}

\noindent\emph{Proof sketch.} By (a), (b) and (d), the achievers of each member of $R$ form a disjunctive action landmark, and by (c) these landmarks are pairwise disjoint \citep{karpas2009landmarks,helmert2009lmcut}. Appendix~\ref{app:hardness-proofs} gives the full proof. \qed

Here $R$ holds, for each unit, the root $\{\mathit{done}_u\}$ with the unit's requirements as children, so $\lb=\delta_{p_A}n_A+\delta_{p_B}n_B$. A task is \emph{accepted} only if a check that reads the written files verifies conditions (a)--(d) and the planted plan, replayed on the same files, reaches the goal with length $\lb$. There is no fallback to search. We replay plans by \emph{native replay}, through a bridge to Fast Downward's state engine \citep{helmert2006fd,helmert2009concise}.

\begin{proposition}[Matching]\label{prop:matching}
Let $\task^{\mathrm{h}}$ be an accepted hard task and $\task^{v}$ an accepted control of its group. They have the same objects, facts, ground action names, initial state and goal. Each action has the same preconditions in both, and the same effects except for the demand facts $\mathit{dem}_j$ that option actions add. Acceptance guarantees that $\vstar(\task^{\mathrm{h}})=\vstar(\task^{v})=\delta_{p_A}n_A+\delta_{p_B}n_B$.
\end{proposition}

\begin{proposition}[Equal plan sets]\label{prop:plans}
Let an accepted hard task and its decoupled control have the same set of satisfying allocations. Then every action sequence is a plan for both or for neither. After any common prefix the two tasks have the same optimal remaining length, possibly infinite.
\end{proposition}

\noindent Appendix~\ref{app:hardness-proofs} proves both. The premise of Proposition~\ref{prop:plans} holds in every parity group, because $x^*$ is the only satisfying allocation of both systems. There the hard task and its decoupled control have the same plans and the same dead ends, and decoupling changes only whether delete relaxation detects the dead-end half-prefixes (Proposition~\ref{prop:prefix}).

\section{V-Conflicts at Every WL Dimension}\label{sec:expressivity}

\citet{drexler2024symmetries} found no $\kfwl{2}$ V-conflicts in their sample from 18 benchmark domains. We construct a single STRIPS domain in which no fixed WL dimension suffices to recover optimal plan length under either of two published graph encodings of a state and its goal. Both encodings include static facts, that is, facts that no action of the domain adds or deletes. The Instance Learning Graph (ILG) \citep[Def.~3.1]{chen2024return} has a vertex for each object and for each atom of the state or goal. An atom vertex is colored by its predicate and goal status and is joined to the vertex of its $i$-th argument by an edge labeled $i$. The object graph \citep[Def.~11]{drexler2024symmetries} has a vertex for each object and, for each true atom, a vertex for each argument position, colored by predicate and position. Each position vertex is joined to its object and to the next position of the same atom, and goal atoms are encoded in the same way under separate goal predicates (Appendix~\ref{app:encodings}). Neither encoding includes the action schemas.

Here $n$, $m$ and $d$ denote the numbers of vertices and edges and the degree of a base graph $B$, $e$ an edge and $c$ a customer, unrelated to the symbols of Section~\ref{sec:hardness}.

\begin{definition}[CFI task]\label{def:cfi-task}
Let $B$ be a connected simple $d$-regular graph with $n$ vertices, $m$ edges and $d\ge 2$. At each vertex $v$ create a facility $f_{v,S}$ for every even subset $S$ of the edges incident to $v$. Each edge $e$ has two customers $c_{e,0},c_{e,1}$. Initially $\mathit{facility}(f_{v,S})$ holds, and each such facility has an $\mathit{adj}$ arc to $c_{e,[e\in S]}$ for every incident edge $e$, where $[e\in S]$ is 1 if $e\in S$ and 0 otherwise. The goal requires $\mathit{covered}(c)$ for every customer $c$. This is the \emph{untwisted} CFI task on $B$. The \emph{twisted} CFI task fixes one edge $e_0$ and one of its endpoints $u$ and connects every facility at $u$ to the other customer of $e_0$, that is, to $c_{e_0,1-[e_0\in S]}$; this change is a \emph{twist}.
\end{definition}

The unit-cost \emph{step} domain has two actions. Action $\mathit{select}(f)$ requires $\mathit{facility}(f)$ and adds $\mathit{selected}(f)$. Action $\mathit{cover}(f,c)$ requires $\mathit{selected}(f)$ and $\mathit{adj}(f,c)$ and adds $\mathit{covered}(c)$. The \emph{fold} domain replaces $\mathit{cover}$ by $\mathit{select}$-$d(f,c_1,\ldots,c_d)$, which requires $\mathit{facility}(f)$ and every $\mathit{adj}(f,c_i)$, and selects $f$ and covers $c_1,\ldots,c_d$ in one action. Because $\mathit{select}$-$d$ has $d$ customer parameters, fold is a different domain for each degree $d$, while step is one domain for every base graph. Proposition~\ref{prop:within} below therefore uses step.

\begin{proposition}\label{prop:cfi-values}
Let $B$ be as in Definition~\ref{def:cfi-task}, and let $t=1$ for the twisted and $t=0$ for the untwisted CFI task on $B$. In the fold domain, the initial state has optimal plan length $n+((m+t)\bmod 2)$, unless $B$ is bipartite of even degree, in which case both tasks have optimal length $n$. In the step domain, each of these lengths increases by $2m$, one cover action per customer.
\end{proposition}

\noindent The proof (Appendix~\ref{app:expressivity-proofs}) counts selections: at least $n$ are needed, and unless $B$ is bipartite of even degree, a plan with exactly $n$ picks one even subset per vertex, which the twist allows exactly when $m+t$ is even.

\paragraph{Two states of one instance.}
We now add to the step domain static $\mathit{partner}$ facts, which pair the two customers of each edge in both directions. We also add the action $\mathit{rewire}(f,c,c')$, which requires $\mathit{adj}(f,c)$ and $\mathit{partner}(c,c')$, deletes $\mathit{adj}(f,c)$ and adds $\mathit{adj}(f,c')$. With rewire, $\mathit{adj}$ facts are no longer static. Let $s_0$ be the initial state of the untwisted CFI task with partner facts. The twisted endpoint $u$ has $2^{d-1}$ facilities, each with one arc on the twisted edge $e_0$. Rewiring each of these arcs to the partner customer gives a state $s_1$ whose $\mathit{adj}$ facts are those of the twisted task. Hence $s_1$ is reachable from $s_0$ by $2^{d-1}$ rewires, and the two states share all static facts and the goal.

\begin{proposition}\label{prop:within}
Let $k\ge 2$ and $B=K_{k+2}$, so that $n=k+2$ and $m=(k+2)(k+1)/2$. In the step domain with partner facts and rewire, the states $s_0$ and $s_1$ of the CFI task on $B$ have optimal plan lengths $(k+2)^2+(m\bmod 2)$ and $(k+2)^2+((m+1)\bmod 2)$. Thus $s_0$ is the shorter state exactly when $m$ is even, that is, when $k\equiv 2$ or $3 \pmod 4$. Under both the ILG and the object graph, $s_0$ and $s_1$ are equal under $\kfwl{k}$, and $\kfwl{(k+1)}$ separates them.
\end{proposition}

\noindent The appendix proves both directions. The lower bound adapts \citet[Lemmas~11--12]{neuen2023homomorphism}: renaming the two customers of an edge moves the twist from one endpoint to the other, and on $K_{k+2}$ it can always be moved away from the base vertices that a $k$-tuple and one replacement vertex touch. Conversely, $\kfwl{(k+1)}$ detects whether $k+2$ facilities with pairwise disjoint neighborhoods exist, which holds in exactly one of the two states. For the lower bound alone, a torus of fixed degree four suffices (Appendix~\ref{app:expressivity-proofs}).

\begin{table}[t]
\centering
\footnotesize
\setlength{\tabcolsep}{3pt}
\begin{tabular}{@{}lcrccc@{}}
\toprule
Pair & $\vstar$ & Vertices & $\kwl{1}$ & $\kfwl{2}$ & $\kfwl{3}$ \\
\midrule
$C_8$ / $2C_4$ & 3/4 & 40/56 & $=$ & $\ne$ & \\
$C_{12}$ / $3C_4$ & 4/6 & 60/84 & $=$ & $\ne$ & \\
\midrule
$\cfi(K_3)$, tw 2 & 4/3 & 36/48 & $=$ & $\ne$ & $\ne$ \\
$\cfi(K_4)$, tw 3 & 4/5 & 104/152 & $=$ & $=$ & $\ne$ \\
\quad $+$ Gripper & 9/10 & 123/175 & $=$ & $=$ & $\ne$ \\
\quad $s_0$ / $s_1$ (rewire) & 4/5 & 116/176 & $=$ & $=$ & $\ne$ \\
$\cfi(\text{prism})$, tw 3 & 7/6 & 156/228 & $=$ & $=$ & $\ne$ \\
$\cfi(K_{3,3})$, tw 3 & 7/6 & 156/228 & $=$ & $=$ & $\ne$ \\
$\cfi(K_5)$, tw 4 & 5/6 & 280/-- & $=$ & $=$ & $=$ \\
\bottomrule
\end{tabular}
\caption{Optimal lengths and joint WL tests. The cycle rows are domination tasks. The CFI rows use the fold domain and list the untwisted, then the twisted task; for $s_0/s_1$ the step domain of Proposition~\ref{prop:within} gives 16/17 on the same graphs. Vertices: sizes of the ILG / object graph; --: not computed. $=$: equal histograms in every round until the joint partition stops refining. $\ne$: separated. A blank cell was not computed; separation there follows from separation at a lower dimension. Both encodings agree wherever both were tested, and the $K_5$ verdicts use the ILG. tw: treewidth of the base graph.}
\label{tab:expressivity}
\end{table}

\paragraph{Finite checks.}
Table~\ref{tab:expressivity} lists our finite checks. The two cycle rows are ordinary domination tasks, which give V-conflicts that $\kwl{1}$ misses and $\kfwl{2}$ separates. In the CFI rows the verdicts follow the treewidth of the base graph: $\kfwl{2}$ separates only the treewidth-2 row, $\kfwl{3}$ the treewidth-3 rows, and the treewidth-4 row $K_5$ stays equal under $\kfwl{3}$. Even without static facts, $\kfwl{2}$ leaves the within-instance pair $(s_0,s_1)$ on $K_4$ equal under both encodings. A search algorithm can still tell the two states apart by expanding their successors: LM-cut with SSS finds optimal plans of lengths 16 and 17 in step after 62 and 245 expansions (Appendix~\ref{app:verification}).

\section{Experiments}\label{sec:experiments}

\subsection{Setup}\label{sec:exp-setup}

We generated 96 matched groups from two parent pairs (Blocks with Satellite or Gripper), four sizes $n\in\{8,12,16,20\}$, three demand types and four seeds (1--4), and 96 more from seeds 5--8 for a replication. All groups passed certification. To compare them with tasks built from existing PDDL files, we also generated sets with further generators (Appendix~\ref{app:pipeline}): \emph{baseline fusion} as in PDDLFuse \citep{khandelwal2025pddlfuse}, in three settings (B-def, B-div, B-filter); the \emph{Chain} profile, which chains milestones across two parents so that every plan uses both; and the \emph{Route} template, which gates a Blocks, Gripper or Satellite goal at the midpoint of a Grid route. We call an optimal cost \emph{certified} when a replayed plan matches a lower bound checked without a planner, as in the matched groups and Route, and \emph{search-certified} when optimal search proved it during generation. Appendix~\ref{app:sets} describes all sets, including two samples of existing benchmark problems (Ref-C and Ref-P).

We used Fast Downward \citep{helmert2006fd} revision 487e33cd and focus on four of its 11 configurations (Table~\ref{app:tab-configs}): LAMA-first, Lazy FF, A$^*$ with LM-cut, and A$^*$ with LM-cut and SSS, which we call LM-cut with SSS. Each configuration had one 10\,s CPU attempt per task, with translation charged to the budget and a 4\,GiB memory limit. A plan counts only if it passes native replay within the budget. All runs used one Apple M1 Pro with three to five concurrent workers, so absolute times depend on this machine. Timeouts of subsamples were rerun at 60 and 300\,s, and separate 300\,s follow-up studies reran every hard task (Appendix~\ref{app:limits}).

\begin{figure*}[t]
\centering
\includegraphics[width=\textwidth]{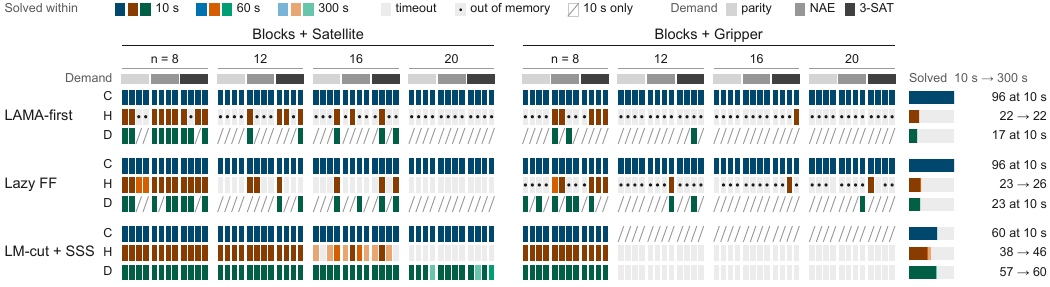}
\caption{Solve status of LAMA-first, Lazy FF and LM-cut with SSS on the 96 matched groups, ordered by parent pair, size $n$, demand type (gray strip) and seed. Each column is one group; rows show the compatible control (C), the hard task (H) and the decoupled control (D). The shade gives the first limit (10, 60 or 300\,s) within which the task was solved. H rows, and the D row for LM-cut with SSS, come from the 300\,s follow-up studies, the other rows from the 10\,s campaign. Gray cells are failures at 300\,s, by timeout or by exhausting memory (dot); hatched cells are 10\,s failures that were not rerun. Bars give coverage at 10\,s and, where a follow-up study exists, at 300\,s. Each tile is one run on one ordering of the task files, and for the greedy configurations which hard tasks are solved changes with that ordering. Appendix~\ref{app:secondary} explains why the D bar shows 57 where Table~\ref{tab:paired} shows 56.}
\label{fig:coverage}
\end{figure*}

\subsection{Search at Fixed Optimal Length}\label{sec:exp-fixed}

\begin{table}[t]
\centering\footnotesize
\setlength{\tabcolsep}{1.8pt}
\begin{tabular}{@{}lrrrrrrr@{}}
\toprule
Configuration & Both & H only & Ctrl only & Neither & $p_M$ & $p_S$ & Ratio\\
\midrule
\tableinput generated/paired.tex
\bottomrule
\end{tabular}
\caption{Paired results at 10\,s. Each row partitions the 96 groups by whether the configuration solved both the hard task and the control, only the hard task, only the control, or neither. $p_M$: exact two-sided McNemar test on the discordant pairs. $p_S$: exact two-sided sign test of hard-minus-control expansions on jointly solved pairs. Both are Holm-adjusted over 22 comparisons (11 configurations against both controls). Ratio: median hard/control expansion ratio on jointly solved pairs; for LAMA-first and Lazy FF it depends on the order of definitions in the task files (Section~\ref{sec:exp-fixed}).}
\label{tab:paired}
\end{table}

\paragraph{Compatible control.}
LAMA-first and Lazy FF solved all 96 compatible controls but only 22 and 23 hard tasks within 10\,s (Figure~\ref{fig:coverage}, Table~\ref{tab:paired}). No hard task was solved without its compatible control, and $p_M<.001$ for all four configurations. Because all tasks share domains, a generator and a machine, we read these tests as descriptive. Optimal search shows the same pattern: LM-cut solved 48 compatible controls and 17 hard tasks, and LM-cut with SSS 60 and 38. The expansion comparison is weaker. On pairs solved on both sides, the hard task needed more expansions in 18 of 22 pairs for LAMA-first and 20 of 23 for Lazy FF, with median ratios of 12 and 16, but these ratios fell to between 1.1 and 6.4 under reordered task files and on the replication groups. Coverage is therefore our main measure of the gap, and the ratios indicate only its direction.

\begin{figure}[t]
\centering
\includegraphics[width=\columnwidth]{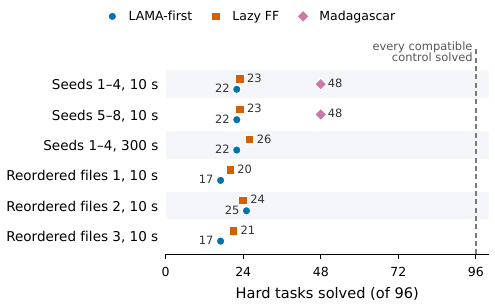}
\caption{Hard tasks solved (of 96) in the follow-up studies: the original groups (seeds 1--4) and the replication (seeds 5--8) at 10\,s, the original groups at 300\,s, and three reordered and renamed versions of the original task files at 10\,s. Madagascar ran in the first two rows only. In every 10\,s row, every compatible control was solved (dashed line). The 300\,s study ran only the hard tasks, whose compatible controls were all solved within 10\,s.}
\label{fig:followups}
\end{figure}

\paragraph{Robustness.}
Figure~\ref{fig:followups} collects the follow-up studies (Appendix~\ref{app:followups}). All but the effect-matched controls ran under protocols recorded before the first search (deviations in Appendices~\ref{app:secondary} and~\ref{app:sat-planner}). A 300\,s budget added no hard task for LAMA-first, whose other 74 runs exhausted memory, and three for Lazy FF. On 96 new groups (seeds 5--8), LAMA-first and Lazy FF again solved all compatible controls and 22 and 23 hard tasks, but different ones. Under three reordered and renamed versions of the task files, every compatible control was solved and hard coverage ranged from 17 to 25. The solved hard tasks changed with the version in 22 and 37 groups, so a single 10\,s outcome on a hard task is one sample of an order-dependent result. In the parity groups, two further controls that allow every allocation but add as many demand facts per option as the hard task left the gap in place. The SAT-based planner Madagascar (MpC), which shares no code with Fast Downward, solved all 96 compatible controls and 48 hard tasks in each sample (Holm-adjusted exact McNemar $p<10^{-13}$), so the gap is not specific to Fast Downward.

\paragraph{Decoupled control.}
LAMA-first solved 17 decoupled controls and Lazy FF 23, against 22 and 23 hard tasks. LM-cut with SSS solved 56 decoupled controls against 38 hard tasks, and 60 against 46 at 300\,s, with all 14 discordant pairs favoring the control. Outside the parity groups, decoupling also changes which allocations satisfy the demands. In the parity groups it does not: there the decoupled control has the plans of the hard task (Proposition~\ref{prop:plans}), and 4,640 half-prefixes of the hard tasks, but none of the controls, are dead ends with a relaxed plan. On these 32 groups LM-cut with SSS solved 12 hard and 19 decoupled tasks at 10\,s, with all seven discordant pairs favoring the control, and 15 against 20 at 300\,s (five discordant pairs, unadjusted $p=.0625$). Madagascar solved about as many decoupled controls as hard tasks in each sample (51 and 50 against 48). The dead ends of Proposition~\ref{prop:prefix} thus exist in the hard tasks, but the data link them to search effort only for LM-cut with SSS.

\subsection{Optimal Length and Effort Across Sets}\label{sec:exp-length}

\begin{figure*}[t]
\centering
\includegraphics[width=\textwidth]{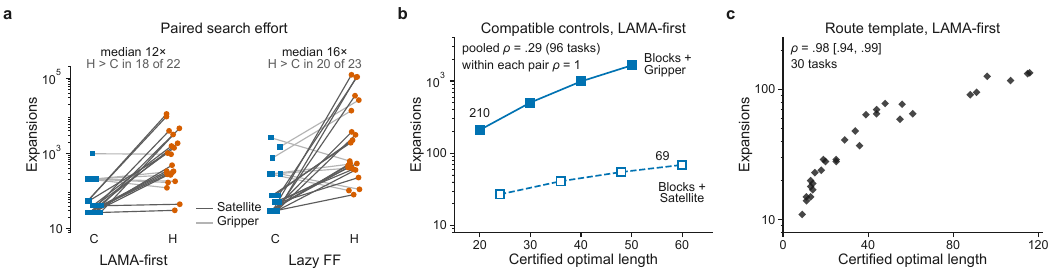}
\caption{State expansions of tasks solved within 10\,s, on logarithmic vertical axes. (a)~Hard (H) and compatible (C) tasks of each group solved on both sides, joined by a line; labels give the median hard/compatible ratio and the number of pairs in which the hard task needed more expansions, for the original task files only. (b)~LAMA-first on the 96 compatible controls; filled squares and solid line: Blocks--Gripper, hollow squares and dashed line: Blocks--Satellite. Each square summarizes 12 tasks with identical expansion counts. Spearman's $\rho$ is $.29$ pooled and 1 within each parent pair. (c)~LAMA-first on the 30 measured Route tasks, with the 95\% bootstrap interval for $\rho$. Longer Grid routes in this template also add required actions, so length and task size grow together.}
\label{fig:effort}
\end{figure*}

Here the optimal length varies, and we ask how well it predicts the number of expansions, using Spearman's $\rho$ with 95\% bootstrap intervals (Appendix~\ref{app:length}). All sets in this comparison have unit costs, and the correlations condition on success. Within single generators and parent pairs, longer tasks took more expansions. For LAMA-first, $\rho=.98$ $[.94,.99]$ on 30 Route tasks, $.72$ on 53 Chain tasks, and 1 within each parent pair of the compatible controls (Figure~\ref{fig:effort}). On Route, however, the number of ground operators correlates just as strongly ($\rho=.98$), so this correlation does not separate length from task size. Pooling lowered the correlation. Over both parent pairs of the compatible controls, $\rho=.29$: LAMA-first expanded 210 states at length 20 with Gripper but only 69 at length 60 with Satellite. Over the solved tasks of the matched groups, which pool the three variants of each group, LAMA-first gave $\rho=.15$ $[-.01,.31]$, and on the other generated sets $\rho$ lay between .15 and .41 (Appendix~\ref{app:length}). The hard tasks have the same optimal length as their controls and still lose most of the coverage.

\subsection{Certificates and Parent Necessity}\label{sec:exp-cert}

The witness plans of all \PValid{} generated tasks passed native replay. Optimal configurations solved 185 of the 318 tested tasks with certified costs and all 265 with search-certified costs, each at the recorded cost; for the search-certified costs this check is partly circular (Appendix~\ref{app:cert}). A fused task is \emph{parent-necessary} if every plan uses actions of both parents, which we decide by deleting the action schemas of one parent at a time and testing whether the reduced task stays solvable (Appendix~\ref{app:additive}). Under baseline fusion, all ten B-def tasks and \DivOne{} of the 66 B-div tasks admitted a plan that uses one parent only. B-filter keeps only tasks whose goal does not decompose and whose recorded optimal plan uses both parents. It filled 21 of its 120 requested slots, and all 21 tasks required both parents.

\paragraph{Availability.}
A sample of 24 matched groups (seed 1 of every demand type, parent pair and size) with witness plans and certificates, the outcomes of all runs, and scripts that replay the witness plans and recompute the reported counts and tests are available at {\small\mbox{\url{https://github.com/khvedant02/pddl-twins}}}.
The generator and the remaining tasks are not yet public.

\section{Related Work}
\label{sec:related}

\paragraph{Generating and measuring difficulty.}
Domain-independent generators use reinforcement learning (NeSIG; \citealp{nunezmolina2024nesig}), answer set programming \citep{grundke2025domain}, language models with soundness checks \citep{muller2026i2g}, or planning with semantic information supplied by the user \citep{fuentetaja2012planning}, and \citet{katz2023generating} prescribe causal structure in generated SAS$^+$ tasks. NeSIG's journal version measures difficulty by the expansions of Fast Downward configurations, including LAMA-first and Lazy FF \citep{nesig2026}. Other work varies resource availability \citep{nakhost2012resource} or analyzes how the delete relaxation shapes the search spaces of benchmark domains \citep{hoffmann2005where,hoffmann2011torchlight}. None of these builds tasks that differ only in how their choices interact. The closest work is \citet{hoffmann2007structure}, who group instances by domain, size and optimal length and relate the effort of a SAT solver that proves plan optimality to goal asymmetry. A hard task and its compatible control share not only the optimal length but also the minimum cost of reaching each goal fact on its own (Appendix~\ref{app:secondary}), so a difference in effort between them must come from achieving the goals together.

\paragraph{Certificates.}
Prior work certifies a planner's output: unsolvability \citep{eriksson2017unsolvability}, optimality \citep{mugdan2023optimality} and lower bounds by proof logging \citep{dold2025proof}. We certify a property of the task, its optimal cost, before any planner runs, in the matched groups and the Route template.

\paragraph{Expressivity.}
State encodings constrain what learned heuristics and policies can represent \citep{stahlberg2022icaps,horcik2024expressiveness,stahlberg2025expressive}. Other learned heuristics take other inputs, such as deep networks for pathfinding problems \citep{khandelwal2024foundation,agostinelli2024specifying} or logic programs found by inductive logic programming \citep{panta2025ilp}, and our WL results say nothing about them. \citet[Corollary~4.5]{chen2024return} give tasks with equal ILG features under color refinement and optimal costs $\infty$ and 2, and \citet{drexler2024symmetries} find no V-conflicts under $\kfwl{2}$ in their sample of benchmark domains. Beyond planning, for every fixed WL dimension there are two 3-SAT formulas, one satisfiable and one not, whose literal--clause graphs the test does not separate \citep{peltonen2026sat}. We give such pairs for planning: two reachable states of one instance of a fixed domain, for every $k\ge2$.

\section{Conclusion}\label{sec:conclusion}

A matched group fixes the objects, ground action names, initial state, goal and certified optimal length of a task and changes only which demands each choice achieves. Within 10\,s, LAMA-first and Lazy FF solved all 96 compatible controls but only 22 and 23 of the 96 hard tasks, and the gap held at 300\,s, on 96 new groups, under reordered task files, with matched numbers of demand effects and for the SAT planner Madagascar. Tasks of equal optimal length can therefore differ widely in how hard they are for a planner. The hard tasks contain dead ends that delete-relaxation heuristics cannot recognize, but only LM-cut with SSS solved clearly more tasks where these dead ends are recognizable. All timings come from one machine, and the greedy outcomes on hard tasks vary with the order of definitions in the task files.

For learned heuristics, for every $k\ge2$ one fixed STRIPS domain has two reachable states whose optimal lengths differ by one and that $\kfwl{k}$ does not separate under two published encodings, so a predictor that sees only these colorings must err on one of them. Measuring how often such pairs occur in benchmark domains is left for future work.

\section*{Broader Impact}
A benchmark designer could make a planner look strong or weak by changing the mix of hard tasks, controls and generated sets in a benchmark. Reporting the generation parameters and results by set and family lets readers see that choice. Users selecting a planner for an application should also evaluate it on representative tasks from that application.

\bibliographystyle{plainnat}
\bibliography{references}

\clearpage
\appendix
\setcounter{definition}{0}\setcounter{proposition}{0}\setcounter{observation}{0}
\setcounter{table}{0}\setcounter{figure}{0}
\renewcommand{\thedefinition}{A\arabic{definition}}
\renewcommand{\theproposition}{A\arabic{proposition}}
\renewcommand{\theobservation}{A\arabic{observation}}
\renewcommand{\thetable}{A\arabic{table}}
\renewcommand{\thefigure}{A\arabic{figure}}
\renewcommand{\theHtable}{A\arabic{table}}\renewcommand{\theHfigure}{A\arabic{figure}}
\renewcommand{\theHdefinition}{A\arabic{definition}}\renewcommand{\theHproposition}{A\arabic{proposition}}\renewcommand{\theHobservation}{A\arabic{observation}}
\section{Supporting Generators}
\label{app:pipeline}

To compare the matched groups with tasks built from existing PDDL files, we use the further generators below. Every generated task comes with a witness plan, which we check by \emph{native replay}, that is, by replaying the plan on the written PDDL files through a bridge to Fast Downward's state engine \citep{helmert2006fd,helmert2009concise}. We call an optimal cost \emph{certified} when a replayed plan matches a lower bound that is checked without a planner, as in the matched groups and the Route template below. We call it \emph{search-certified} when optimal search proves it, and \emph{exact} in either case.

\emph{Baseline fusion} follows PDDLFuse \citep{khandelwal2025pddlfuse}. It renames colliding symbols, joins two domains and applies the randomized action mutations of PDDLFuse (Appendix~\ref{app:baseline}). Its goals are mined from walks biased by fact novelty, the measure of \citet{lipovetzky2012width}, and its exact costs are search-certified. The \emph{Chain} profile alternates milestones between the two parents and adds each milestone as a precondition to every achiever of the next, so every plan uses both parents (Appendix~\ref{app:constrained}). Its exact costs are also search-certified. The \emph{Route} template gates a Blocks, Gripper or Satellite goal at the midpoint of a Grid route (Appendix~\ref{app:certified}). A structural lower bound, checked without a planner (its resource part is a breadth-first search over at most 15 states), matches the length of its planted plan, so its costs are certified (Proposition~\ref{app:prop-route-lb}). The \emph{universal} generator (Univ.) keeps a single domain unchanged. It selects goals that no state in a shallower breadth-first layer satisfies, or derives goals from walks, and its costs are search-certified, either by complete breadth-first layers or by optimal search (Appendix~\ref{app:universal}).

Appendix~\ref{app:additive} gives the test of whether a fused task needs both parents. Table~\ref{app:tab-certificates} shows how the optimal cost of each generated set is established. Only the matched groups (Proposition~\ref{prop:lb}) and the Route template (Proposition~\ref{app:prop-route-lb}) have structural lower bounds that a replayed plan matches without a planner. In the other sets, every task with an exact cost is search-certified: an optimal search proves the cost. The remaining 21 tasks have bounds only.

\begin{table*}[t]
\centering\footnotesize
\begin{tabular}{@{}lrl@{}}
\toprule
Set & Tasks & How the optimal cost is established\\
\midrule
Hard, all variants & 288 & landmark-forest bound (Proposition~\ref{prop:lb}) matched by the replayed planted plan\\
Route & 40 & Route bound (Proposition~\ref{app:prop-route-lb}) matched by the replayed witness\\
B-def & 10 & A$^*$ with LM-cut 5; uniform-cost search 5\\
B-div & 66 & A$^*$ with LM-cut 59; uniform-cost search 2; bounds only 5\\
B-filter & 21 & A$^*$ with LM-cut 18; uniform-cost search 3\\
Chain & 69 & A$^*$ with LM-cut 53; bounds only 16\\
Univ. & 497 & complete breadth-first layers 168; A$^*$ with LM-cut 283; blind A$^*$ 46\\
\bottomrule
\end{tabular}
\caption{Certificates of the generated sets. Tasks are all generated tasks of a set (column Total of Table~\ref{tab:sets}). A task with bounds only has a lower and an upper bound but no exact cost, and it does not count as exact in Table~\ref{tab:sets}.}
\label{app:tab-certificates}
\end{table*}

\subsection{Alignment and Baseline Mutation}
\label{app:baseline}

Alignment renames every symbol of the second parent $p_B$ that collides with a name of the first parent $p_A$, so that the parents' predicate sets become disjoint. The map $\sigma$ assigns each predicate and action schema to its parent, and a literal to the parent of its predicate. The fused domain and the fused initial state are the unions of those of the parents.

Baseline fusion applies the randomized action mutations of our earlier fusion generator, PDDLFuse \citep{khandelwal2025pddlfuse}, which remove precondition and effect literals and add type-compatible literals of the other parent at random. Goals conjoin literals that change along walks biased by fact novelty, the measure of \citet{lipovetzky2012width}, and the loop-erased walk is the witness. The diverse preset (B-div, B-filter) keeps more of each action's source literals and favors longer walks. B-filter also requires goal literals from both parents and then applies the plan filter of Definition~\ref{app:def-coupling}. The costs of fused tasks are search-certified (Table~\ref{app:tab-certificates}). A uniform-cost search runs first, under limits on time and expansions, and if it selects a goal state for expansion, the cost of that state is optimal. Otherwise A$^*$ with LM-cut \citep{helmert2009lmcut} runs, and its plan is replayed. If neither search finishes, the task keeps bounds only: the cost of the last state that uniform-cost search selected, and the cost of the witness.

\subsection{Chain Profile}
\label{app:constrained}

The Chain profile chains milestones across the two parents, so that every plan must alternate between them. It uses only STRIPS parents, the 46 directories counted in Section~\ref{sec:experiments}.

A milestone is a literal that is false in the initial state and becomes true on a walk in one parent, so a negative milestone marks the deletion of an initially true fact. \sys{} picks milestones $m_0,\dots,m_D$ from alternating parents, in walk order. Mutation never adds, removes or edits a literal over a milestone predicate.

The gates are added to the ground task: for $j\ge1$, every ground achiever of $m_j$ gains the precondition $m_{j-1}$, and the written domain lists the ground actions in place of the schemas. The witness concatenates the walk segments that reach $m_0,\dots,m_D$. The goal contains $m_D$ and literals of both parents, and no milestone holds initially.

\begin{observation}\label{app:obs-constrained}
Every plan of a Chain task has steps $t_0<\dots<t_D$ such that step $t_j$ achieves $m_j$ and is an action of parent $\sigma(m_j)$. Hence every plan uses actions of both parents.
\end{observation}

\noindent Mutation never adds a literal over a milestone predicate to an effect, and the parents' predicates are disjoint, so only actions of parent $\sigma(m_j)$ achieve $m_j$. We argue backwards from $m_D$. Since $m_D$ is in the goal and false initially, some step $t_D$ achieves it. That step has the precondition $m_{D-1}$, which is also false initially, so an earlier step $t_{D-1}$ achieves $m_{D-1}$. Repeating the argument down to $m_0$ gives all steps. The observation does not imply that the task passes the plan filter of Definition~\ref{app:def-coupling}.

\paragraph{Example.}
In one generated Depot--Thoughtful task, the milestones are $m_0=\mathit{lifting}(\mathit{hoist2},\mathit{crate1})$ from Depot, $m_1=\neg\mathit{bottomcol}(\mathit{d2})$ from Thoughtful and $m_2=\mathit{on}(\mathit{crate0},\mathit{pallet0})$ from Depot. The twelve ground Thoughtful actions that delete $\mathit{bottomcol}(\mathit{d2})$ gain the precondition $m_0$, and the single ground Depot action that achieves $m_2$ gains the precondition $m_1$. The goal contains $m_2$. A plan must therefore delete $\mathit{bottomcol}(\mathit{d2})$ while hoist2 is lifting crate1, and only afterwards put crate0 on pallet0. It cannot solve the two parents one after the other.

\subsection{Route Template}
\label{app:certified}

The Route template places a \emph{resource instance}, a fixed small instance of Blocks, Gripper or Satellite, at the midpoint of a Grid route. The Grid instance has a corridor $p_0,\dots,p_L$, on which the robot starts at $p_0$, and a branch of $b$ cells attached at $p_\alpha$ with $\alpha<\lfloor L/2\rfloor$. The key lies at the end of the branch, and the last $\lambda$ cells of the corridor are locked. The Grid goal is to be at $p_L$ holding the key with every lock open. The resource instances have optimal length $\ell_O=2$ (Blocks), $3$ (Gripper) or $4$ (Satellite). Neither parent is mutated. After grounding, every achiever of the resource goal atom requires the robot at $p_{\lfloor L/2\rfloor}$, and every achiever of the robot at $p_L$ requires the resource goal atom. The written domain lists these ground actions in place of the schemas. The planted witness fetches the key, walks to the midpoint, solves the resource instance and continues to $p_L$, unlocking the locked cells on the way. It has $L+2b+\lambda+1+\ell_O$ steps. The 40 generated tasks have optimal costs from 9 to 116.

\paragraph{Example.}
The first archived Route task has $L=4$, a one-cell branch at $p_0$ ($b=1$, $\alpha=0$), two locked cells $p_3$ and $p_4$ ($\lambda=2$) and a Blocks instance whose goal stacks one of two blocks on the other ($\ell_O=2$). Its witness moves to the branch cell, picks up the key, returns to $p_0$ and moves on to the midpoint $p_2$. It then stacks the blocks in two actions, and finally unlocks and enters $p_3$ and then $p_4$. These are four moves, one key pickup, two Blocks actions, two unlocks and two more moves, 11 steps in all. This equals $L+2b+\lambda+1+\ell_O=4+2+2+1+2$ and the bound of Proposition~\ref{app:prop-route-lb}.

\subsection{Route Bound}
\label{app:route-lb}

\begin{definition}[Conditions of the Route bound]\label{app:def-route-lb}
Let $\task$ be a ground task with unit costs whose goal may contain negative literals $\neg\mathit{locked}(v)$. Its facts split by predicate into Grid facts $F_{\mathrm{grid}}$ and resource facts $F_{\mathrm{res}}$. Write $\mathit{rob}(v)$, $\mathit{hold}$ and $\mathit{key}(v)$ for the Grid atoms \texttt{at-robot}$(v)$, \texttt{holding}(key) and \texttt{at}(key,$v$). These atoms and all atoms $\mathit{locked}(v)$ belong to $F_{\mathrm{grid}}$. Let $E=\{(u,v):\mathit{conn}(u,v)\in\init\}$ with path distance $d_E$, and $\Lambda=\{\mathit{locked}(v)\in\init:\neg\mathit{locked}(v)\in\goal\}$. An action is a \emph{move} if it adds or deletes an atom $\mathit{rob}(\cdot)$, an \emph{acquisition} if it adds $\mathit{hold}$ and does not have $\mathit{hold}$ as a positive precondition, and an \emph{unlock} if it deletes an atom of $\Lambda$. The conditions are:
(C1)~$\init$ has exactly one atom $\mathit{rob}(s)$, and $\goal$ contains $\mathit{hold}$ and exactly one positive atom $\mathit{rob}(t)$. Either $\mathit{hold}\in\init$ and $\init$ has no atom $\mathit{key}(\cdot)$, or $\mathit{hold}\notin\init$ and $\init$ has exactly one, $\mathit{key}(v_k)$.
(C2)~No action has effects on both $F_{\mathrm{grid}}$ and $F_{\mathrm{res}}$.
(C3)~Each move deletes exactly one atom of the form $\mathit{rob}(\cdot)$, say $\mathit{rob}(u)$, adds exactly one, say $\mathit{rob}(v)$, has the positive precondition $\mathit{rob}(u)$, and satisfies $(u,v)\in E$.
(C4)~Each acquisition has exactly one positive precondition of the form $\mathit{rob}(\cdot)$, say $\mathit{rob}(v)$, and also has the positive precondition $\mathit{key}(v)$.
(C5)~Each action that adds an atom $\mathit{key}(\cdot)$ has the positive precondition $\mathit{hold}$.
(C6)~No action deletes two atoms of $\Lambda$, and no action is more than one of a move, an acquisition and an unlock.
Let $\task_O$ be the projection onto $F_{\mathrm{res}}$: its actions are those with an $F_{\mathrm{res}}$ effect, and their preconditions, the goal and the initial state are restricted to $F_{\mathrm{res}}$. Let $\vstar_{\task_O}$ be its optimal plan length. The bound is $\lb(\task)=\mu+|\Lambda|+[\mathit{hold}\notin\init]+\vstar_{\task_O}$, where $\mu=d_E(s,t)$ if $\mathit{hold}\in\init$ and $\mu=d_E(s,v_k)+d_E(v_k,t)$ otherwise.
\end{definition}

\begin{proposition}[Route bound]\label{app:prop-route-lb}
If a ground task $\task$ with unit costs satisfies conditions (C1)--(C6) of Definition~\ref{app:def-route-lb}, then $\lb(\task)\le\vstar(\task)$.
\end{proposition}

\begin{proof}
Let $\pi$ be a plan. By (C1) and (C3), exactly one atom $\mathit{rob}(\cdot)$ holds throughout, and only moves change it, each along an edge of $E$. Suppose $\mathit{hold}\notin\init$. The first step that makes $\mathit{hold}$ true cannot have $\mathit{hold}$ as a positive precondition, so it is an acquisition. By (C4) the robot is then at some $v$ with $\mathit{key}(v)$ true. Before $\mathit{hold}$ first holds, (C5) prevents any action from adding an atom $\mathit{key}(\cdot)$, so by (C1) only $\mathit{key}(v_k)$ can be true, and $v=v_k$. Hence $\pi$ has at least $\mu$ moves and at least $[\mathit{hold}\notin\init]$ acquisitions. Each atom of $\Lambda$ must be deleted, by distinct steps (C6), so $\pi$ has at least $|\Lambda|$ unlocks. Actions without $F_{\mathrm{res}}$ effects leave $F_{\mathrm{res}}$ unchanged, so the steps with $F_{\mathrm{res}}$ effects form a plan of $\task_O$, of length at least $\vstar_{\task_O}$. By (C2) these steps are neither moves, acquisitions nor unlocks, whose effects lie in $F_{\mathrm{grid}}$, and by (C6) those three kinds are disjoint. The four counts therefore concern distinct steps.
\end{proof}

\noindent In the Route template, $s=p_0$, $t=p_L$ and $v_k$ is the end of the branch, so $\mu=(\alpha+b)+(b+L-\alpha)=L+2b$. Further, $|\Lambda|=\lambda$, $[\mathit{hold}\notin\init]=1$ and $\vstar_{\task_O}=\ell_O$. So $\lb(\task)$ equals the length of the witness, and replaying the witness proves $\vstar(\task)=\lb(\task)$. The checker obtains $\vstar_{\task_O}$ by breadth-first search of the projected resource task, which visits at most 15 states in the 40 generated tasks. No planner is involved. The bound applies only to this template.

\subsection{Parent Necessity and the Plan Filter}
\label{app:additive}

We call a fused task \emph{parent-necessary} if every plan uses actions of both parents. The necessity test below decides this property over all plans. B-filter instead selects tasks with a cheaper filter that looks at the goal structure and at one optimal plan.

\paragraph{Action deletion.}
Each action schema has a recorded source parent, $p_A$ or $p_B$. A schema keeps its source parent even if mutation added literals of the other parent, so it is deleted together with that parent. We delete the schemas of $p_A$ and, separately, those of $p_B$, leaving the other schemas, the objects, the initial state and the original goal unchanged. Each deletion gives a \emph{reduced task}. A plan for a reduced task is also a plan for the full task. Conversely, a plan of the full task that avoids one parent's actions is a plan of the corresponding reduced task. A solvable task is therefore parent-necessary exactly when neither reduced task is solvable. Appendix~\ref{app:secondary} reports the outcomes.

\paragraph{Plan filter.}
The filter runs on the SAS$^+$ task produced by Fast Downward's translator \citep{helmert2009concise}, in which static facts are compiled away. Goal literals on static facts and negative goal literals on multi-valued variables are dropped first. This relaxes the goal, which is acceptable for a selection rule; the necessity test uses the original goal. An operator \emph{reads} the variables of its precondition and effect conditions and \emph{writes} those of its effects.

\begin{definition}[Goal components]\label{app:def-components}
The relevant variables $X_{\mathrm{rel}}$ and operators $\acts_{\mathrm{rel}}$ are the least sets such that goal variables are in $X_{\mathrm{rel}}$, operators that write a variable of $X_{\mathrm{rel}}$ are in $\acts_{\mathrm{rel}}$, and variables read by an operator of $\acts_{\mathrm{rel}}$ are in $X_{\mathrm{rel}}$. Two relevant variables are adjacent if one operator of $\acts_{\mathrm{rel}}$ reads or writes both. A \emph{goal component} is the set of goal facts whose variables lie in one connected component of this adjacency graph.
\end{definition}

\noindent Adjacency also links two variables that an operator only reads. A goal component can therefore be larger than the part of the task that actually interacts, and the test errs toward ``does not decompose''.

\begin{definition}[Decomposition and plan filter]\label{app:def-coupling}
A fused task $\task$ \emph{decomposes} if its goal contains facts of both parents but each goal component contains facts of one parent only. Let $\mathrm{par}(\pi)$ be the set of parents of the actions in $\pi$, and let $\pi^*$ be a plan of exact optimal cost. The \emph{plan filter value} is $\coup(\task)=1$ if $\task$ does not decompose and $\mathrm{par}(\pi^*)=\{p_A,p_B\}$, and $\coup(\task)=0$ if $\task$ decomposes or $\pi^*$ uses one parent only. A task that does not decompose and has only a witness of unproven cost is not classified.
\end{definition}

\noindent The plan $\pi^*$ is a replayed A$^*$ plan with LM-cut, or the witness if its cost equals the exact cost from uniform-cost search. Because $\coup$ examines one optimal plan, another optimal plan may still use one parent only, so only action deletion settles necessity. The generator's plan filter accepts only tasks with $\coup(\task)=1$.

\begin{proposition}[Additivity]\label{app:prop-additive}
Let $\task$ be a SAS$^+$ task without axioms and with the reduced goal above. Let $\Gamma_1,\dots,\Gamma_N$ be its goal components and $\task_j$ the task $\task$ with goal $\Gamma_j$. Then $\hstar(\init)=\sum_j\hstar_{\task_j}(\init)$.
\end{proposition}
\begin{proof}
The variables an operator of $\acts_{\mathrm{rel}}$ reads and the relevant variables it writes lie in one component, and other operators write no relevant variable. So for any plan of $\task$, its subsequence of component-$j$ operators is a plan of $\task_j$, and these subsequences are disjoint ($\ge$). Optimal plans of the $\task_j$, restricted to component-$j$ operators and concatenated, form a plan of $\task$ ($\le$).
\end{proof}

\noindent A decomposed task thus consists of independent subtasks, each with the goal facts of one parent. Its optimal cost is the sum of their optimal costs, and concatenating their optimal plans gives an optimal plan. Such a task often needs both parents (all \DivDecomp{} decomposed B-div tasks do, Appendix~\ref{app:secondary}), but its two parts do not interact, so the filter rejects it. The proposition serves only this selection, and the necessity test does not depend on it.

\subsection{Universal Generator}
\label{app:universal}

The universal generator keeps a source domain and generates new problems for it, starting from diverse reachable states. For tasks with unit costs, it builds breadth-first layers from the initial state, picks a state $s$ at depth $\ell$, and adds literals that hold in $s$ until no state of depth below $\ell$ satisfies their conjunction. If breadth-first search enumerated every state of depth below $\ell$, the optimal cost is exactly $\ell$, and the layer path to $s$ is the witness. Otherwise, and for all tasks with action costs, a walk supplies the goal, and A$^*$ with LM-cut, or blind A$^*$ where LM-cut does not support the task, computes the optimal cost and a plan that replaces the walk as the witness. A problem is accepted if its goal does not hold initially, it does not repeat an earlier problem, its optimal cost is at least 2, and the written files replay the witness at that cost. All 497 accepted problems have search-certified optimal costs: 168 from complete layers, 283 from A$^*$ with LM-cut and 46 from blind A$^*$.

\section{Matched Groups}
\label{app:hardness}

\subsection{Further Details of the Construction}
\label{app:hardness-details}

\paragraph{Adapters and fusion.} The Gripper adapter is non-standard, since it gives each unit its own robot-position fact and lets all units share two grippers. Fusion takes the union of the two adapter problems without the random action edits of baseline fusion (Appendix~\ref{app:baseline}).

\paragraph{Planted 3-SAT.} By default the clause ratio is $\gamma=4.26$. For the greedy planners of Section~\ref{sec:experiments}, the hard planted 3-SAT tasks were indeed the easiest of the three types. Within 10\,s LAMA-first still solved only 11 and Lazy FF 12 of these 32 hard tasks, against all 32 compatible controls.

\paragraph{Variants.} Table~\ref{tab:variants} lists the three variants. In the \emph{hard task}, an option action of $u$ adds $\mathit{dem}_j$ exactly when its literal $(u,b)$ occurs in $C_j$. In the \emph{compatible control}, both options of $u$ add every demand that mentions $u$, so all $2^n$ allocations admit a canonical plan that reaches the goal. Its option actions therefore add more demand facts than those of the hard task, and Section~\ref{sec:experiments} adds parity controls that match this number. The \emph{decoupled control} replaces $C$ by a fresh demand set $C'$ of the same type and size, planted on the same $x^*$, with no cross-parent demand. We build it for $n\ge 8$, which covers all evaluated sizes. With fewer units, at least one parent has at most three units, which is too few to place the required number of distinct demands inside it. In the \emph{constraint graph} of a task, units are vertices and two units are adjacent when they share a demand. Decoupling splits this graph into one component per parent. It may change the number of satisfying allocations, except for parity, where $x^*$ remains the only one. In the decoupled control the two parents form independent subproblems of one task, although units of one parent can still share a resource such as the hand in Blocks. The name refers to the constraint graph and is unrelated to decoupled state-space search \citep{gnad2018decoupled}. We discard a group if its hard task fails the certificate check of Section~\ref{sec:hardness}.

\paragraph{Canonical prefixes.} The argument covers canonical prefixes only. Other action sequences can create further dead ends inside the parent domains, in every variant.

\paragraph{Exponentially many dead ends.} The number of dead ends with a relaxed plan among the half-prefixes of a hard task can be exponential in $n$, while the decoupled control has none. For even $n\ge8$ not divisible by 3, place the units on a cycle that alternates between the parents, and make every three consecutive units one equation, with its right-hand side taken from $x^*$. Adding consecutive rows shows that a null vector satisfies $x_i=x_{i+3}$. Since $3\nmid n$, such a vector is constant, hence zero, and the system has full rank. Every equation crosses parents, so $e_A=0$ and the hard task has $2^{n/2}-1$ half-prefixes that are dead ends with a relaxed plan. The same construction on the units of each parent gives the decoupled control. The evaluated tasks draw their equations at random and do not use this cycle. In the hard tasks of the 32 evaluated parity groups, 4,672 of the 10,880 half-prefixes are open and 32 of them extend (Section~\ref{sec:experiments}). The count concerns states and gives no lower bound on the number of expansions.

\paragraph{Parity in both constructions.} Section~\ref{sec:expressivity} uses the same kind of parity condition as Section~\ref{sec:hardness}, in a different role. In both sections, a parity condition over many units cannot be checked by looking at a few units at a time. In Section~\ref{sec:hardness}, delete relaxation can meet each demand with a different option of the same unit, so it misses the parity condition that makes a prefix a dead end. In Section~\ref{sec:expressivity}, WL tests of bounded dimension miss a parity condition that changes the optimal plan length by one.

\paragraph{File comparison.} As an additional check, the generator compares the written files of each control with those of its hard task. It confirms that the problem files are byte-identical and that the domain files have the same objects, predicates and ground actions, with the same preconditions and effects on every fact other than the auxiliary unit and demand facts. Proposition~\ref{prop:matching} concerns these PDDL files, before translation.

\subsection{Adapters}
\label{app:adapters}

An adapter builds a problem of its parent domain with a given number of units (Section~\ref{sec:hardness}). The experiments use three adapters. In Blocks, a unit stacks a block $t_u$ on one of two table blocks; its one requirement is $\{\mathit{holding}(t_u)\}$, so $\delta_p=2$. In Satellite, a unit images one of two targets; its requirements are that its instrument is powered on, that the instrument is calibrated, and that its satellite points at one of the two targets, so $\delta_p=4$. In Gripper, a unit drops its ball in one of two rooms; its requirements are that a gripper carries the ball and that the robot is at one of the unit's two rooms, so $\delta_p=3$. The ground actions retained by Fast Downward's translator \citep{helmert2006fd} become the actions of the fused task, and fusion only renames shared symbols.

The Gripper adapter gives each unit its own robot-position fact. With a single robot position, the robot would also travel between units, these moves would belong to no requirement set, and the bound of Proposition~\ref{prop:lb} would fall below the length of the planted plan.

\subsection{Demand Encodings and Variants}
\label{app:demands}

Section~\ref{sec:hardness} defines the three demand types; here we give their clause encodings. A parity equation $x_a\oplus x_b\oplus x_c=r$ on three distinct units yields the four clauses that exclude its four wrong-parity patterns, so $n$ equations give $m=4n$ demands. The equations are chosen so that every unit occurs in exactly three of them and the system has rank $n$ over $\mathbb{F}_2$. An NAE constraint on three units requires at least one true and one false literal. We choose the signs so that $x^*$ meets every constraint, and each constraint yields two clauses, so the $2n$ constraints, with every unit in six, also give $m=4n$. A planted 3-SAT demand is a clause on three distinct units with a sign pattern drawn uniformly from the seven that $x^*$ satisfies, and no clause repeats. The decoupled control draws its demands $C'$ in the same way within each parent (Table~\ref{tab:variants}).

\paragraph{Example.}
Let $a,b$ be Blocks units and $c$ a Satellite unit with $x_a\oplus x_b\oplus x_c=1$. The clause $\{(a,1),\allowbreak(b,1),\allowbreak(c,1)\}$, which excludes $000$, becomes a goal fact $\mathit{dem}_j$ added by exactly three ground actions of the hard task: the option-1 stacks of $t_a$ and $t_b$ and the option-1 image of $c$. For Blocks--Satellite with $n=8$, the optimal length is $2\cdot 4+4\cdot 4=24$.

\subsection{A Worked Group}
\label{app:worked}

Consider the archived Blocks--Satellite parity group with $n=8$ and seed~1, which is among the public sample tasks. Unit~0 stacks $t_0$ on one of two table blocks. It occurs in three equations with four clauses each, and its option~0 satisfies two clauses of each equation, so in the hard task each option-0 action adds six demand facts. In the compatible control it adds all twelve demands that mention unit~0, and in the decoupled control six demands of the fresh system, all on Blocks units. The problem file is byte-identical in the three tasks. Its 49 goal facts are 8 $\mathit{done}_u$, 32 $\mathit{dem}_j$ and 9 goals of the parents. All three tasks have 372 ground actions and optimal length 24. The planted allocation $x^*=01110100$ is the only one that satisfies the hard and the decoupled system.

\paragraph{Certificate.}
The forest $R$ of Proposition~\ref{prop:lb} has, for each Blocks unit $u$, the root $\{\mathit{done}_u\}$ with the single child $\{\mathit{holding}(t_u)\}$. For each Satellite unit the root has three children: its instrument is powered on, its instrument is calibrated, and its satellite points at either target. Hence $|R|=2\cdot4+4\cdot4=24$, the length of the replayed planted plan. Units 0--3 are Blocks units, and of the eight equations only $x_0\oplus x_1\oplus x_3=0$ lies within Blocks. A half-prefix is a prefix of a canonical plan that commits exactly the Blocks units (Proposition~\ref{prop:prefix}). The proposition gives $2^{4-1}=8$ open half-prefixes. Only the planted one extends to a plan. The other seven are dead ends with a relaxed plan.

\paragraph{A dead end with a relaxed plan.}
A smaller example shows why delete relaxation misses such dead ends. Figure~\ref{fig:construction}(b) uses two equations, $x\oplus y\oplus z=0$ and $x\oplus y\oplus w=1$. Suppose a plan prefix commits $z=w=0$. Every clause still has an uncommitted variable, so no demand is yet impossible on its own, and the prefix is open. The equations now require $x\oplus y=0$ and $x\oplus y=1$. No completion exists, and the state is a dead end. In the delete relaxation $\mathit{free}_y$ is never deleted. A relaxed plan can commit $x=0$ and then apply both options of $y$. The pair $(x,y)=(0,0)$ adds the demands of the first equation and $(0,1)$ those of the second, so the relaxed goal is reached and $h^+$ is finite. Heuristics based on relaxed reachability, such as $h^{\max}$, $h^{\rm add}$, $h^{\rm FF}$ and LM-cut, therefore cannot report this dead end. In the decoupled control of a parity group, the only open half-prefix is the planted one (Proposition~\ref{prop:prefix}), so no half-prefix is a dead end with a relaxed plan.

\subsection{Replay of All Allocations at Eight Units}
\label{app:allocation-replay}

For every task with $n=8$, the generator writes the canonical plan $\pi(x)$ of each of the $2^8=256$ allocations, checks it by native replay on the written files (Section~\ref{sec:hardness}), and records whether it reaches the goal. It compares this outcome with the clause model, which predicts success exactly for the allocations that satisfy every demand. The 72 tasks with $n=8$ in seeds 1--4 (24 matched groups, three tasks each) and the 72 in seeds 5--8 give 36,864 replays, and all agreed with the clause model. Summed over the 24 tasks of each variant in seeds 1--4, the goal-reaching allocations number 101 in the hard tasks, 77 in the decoupled controls and all 6,144 in the compatible controls. For larger $n$ we check the clause model symbolically on all $2^n$ allocations and replay only the planted plan.

\subsection{Proofs}
\label{app:hardness-proofs}

\paragraph{Proof of Proposition~\ref{prop:prefix}.}
For each allocation of the Blocks units, the half-prefix picks up and stacks the designated block for each unit, and the resulting stacks distinguish the half-prefixes. Each parity equation forbids its four wrong-parity assignments by one three-literal clause each. A half-prefix is therefore open exactly when its bits satisfy the $e_A$ equations that lie within Blocks. These equations are linearly independent because they belong to a full-rank system. Since they involve Blocks units only, they have $2^{n_A-e_A}$ solutions on the $n_A$ Blocks units. Only the restriction of the unique solution $x^*$ extends, and it admits the planted completion. Every other open half-prefix is a dead end, since no action adds $\mathit{free}_u$ and the committed bits differ from those of the only solution. It has a relaxed plan by the preceding argument, because every equation outside those $e_A$ contains a unit of $p_B$, which is still uncommitted. Hence $h^{+}$ is finite there, and so are $h^{\max}$, $h^{\mathrm{add}}$, $h^{\mathrm{FF}}$ and LM-cut. In the decoupled system every equation lies within one parent and each Blocks unit occurs in three equations, so the $3n_A$ occurrences of Blocks units fill exactly $n_A$ equations. The argument above, applied to $C'$ with $n_A$ in place of $e_A$, leaves a single open half-prefix, the restriction of $x^*$, which extends to a plan because $x^*$ satisfies $C'$. Finally, a half-prefix that is not open leaves some demand unmet whose units are all committed. Only option actions of those units add that demand, and each of them requires a fact $\mathit{free}_u$ that no action adds, so even the relaxation cannot reach the goal and $h^+$ is infinite. \qed

\paragraph{Proof of Proposition~\ref{prop:lb}.}
We show by induction on depth in $R$ that every plan contains an action that adds a fact of each $r\in R$. For a root $\{g\}$ this holds by (a) and (b), since $g$ is a positive goal fact that is false initially. Suppose a plan contains an action that adds a fact of $r$, and let $r'$ be a child of $r$. By (d) the first such action has a positive precondition in $r'$. By (b) that fact is false initially, so an earlier action adds it. The achievers of each $r$ thus form a disjunctive action landmark \citep{karpas2009landmarks,helmert2009lmcut}, and by (c) these landmarks are pairwise disjoint, so every plan has at least $|R|$ steps. \qed

\noindent Condition (d) asks for positive preconditions because a negative precondition on an initially false fact holds without any earlier action.

\paragraph{Proof of Proposition~\ref{prop:matching}.}
The structural part holds by construction. The generator writes one problem file per group, and the three variants use it unchanged. Their domains are written from the same ground actions and differ only in which facts $\mathit{dem}_j$ each option action adds (Table~\ref{tab:variants}). The archived audit confirms this for all 96 groups. The three variants have the same problem-file hash and the same hash of predicates, ground action names and all preconditions and effects on facts other than the unit facts $\mathit{free}_u$, $\mathit{done}_u$ and the demand facts. For the unit facts, the audit checks in each task that every option action of unit $u$ has the precondition $\mathit{free}_u$ and the effects $\neg\mathit{free}_u$ and $\mathit{done}_u$, and that no other action has a unit fact in its precondition or effects. For the value, note that no member of $R$ contains a demand fact. The variants agree on every literal other than demand effects, so if conditions (a)--(d) of Proposition~\ref{prop:lb} hold for $R$ in the accepted hard task, they hold in every variant, and every variant has $\vstar\ge|R|$. The planted plan has $|R|$ steps and reaches the goal in every variant, because $x^*$ satisfies $C$ and $C'$ and every allocation satisfies the compatible demands. Hence every variant has $\vstar=|R|=\delta_{p_A}n_A+\delta_{p_B}n_B$. \qed

\paragraph{Proof of Proposition~\ref{prop:plans}.}
Write $\task^{\mathrm h}$ and $\task^{\mathrm d}$ for the two tasks and call a fact \emph{physical} if it is not some $\mathit{dem}_j$. By Proposition~\ref{prop:matching} the tasks have the same action names, and each action has the same preconditions and the same effects on physical facts in both. No precondition contains a demand fact. By induction on length, a sequence $w$ is executable in $\task^{\mathrm h}$ iff it is executable in $\task^{\mathrm d}$, and the two resulting states contain the same physical facts.

A sequence that misses some $\mathit{done}_u$ is a plan for neither task, since every $\mathit{done}_u$ is a goal fact. So let $w$ be executable and let it achieve every $\mathit{done}_u$. Only option actions add $\mathit{done}_u$. Each requires $\mathit{free}_u$ and deletes it, and no action adds it. So $w$ contains exactly one option action per unit $u$, from some $O_u^{x_u}$, which defines an allocation $x(w)$. Demand facts are never deleted, and $\mathit{dem}_j$ is added exactly by the option actions of the literals of clause $j$. Hence after $w$ the fact $\mathit{dem}_j$ holds in $\task^{\mathrm h}$ iff $x(w)$ satisfies $C_j$, and in $\task^{\mathrm d}$ iff $x(w)$ satisfies $C'_j$. The goals of the two tasks coincide on physical facts and both contain every demand fact. So $w$ is a plan for $\task^{\mathrm h}$ iff it reaches the physical goals and $x(w)$ satisfies $C$, and likewise for $\task^{\mathrm d}$ with $C'$. With equal sets of satisfying allocations the two conditions agree.

For the second claim, fix a prefix $w$ executable in both. The continuations $\rho$ such that $w\rho$ is a plan are the same in both tasks, so their minimum lengths agree, and both are infinite when no continuation exists. \qed

\noindent The proof uses parity only through the premise of equal satisfying sets. The compatible control does not meet this premise, since every allocation satisfies its demands.

\begin{observation}\label{app:obs-decoupled}
Consider a decoupled control (so $n\ge8$). Count $\mathit{free}_u$ and $\mathit{done}_u$ as facts of the parent of unit $u$, and $\mathit{dem}_j$ as a fact of the parent whose units clause $j$ mentions. Then every action and every goal fact mentions facts of only one parent. The control is the union of two tasks with disjoint facts and actions, and its optimal length is the sum of theirs.
\end{observation}

\noindent This is the sense in which the two parents of a decoupled control form independent tasks (Section~\ref{sec:hardness}).

\section{Expressivity Pairs}
\label{app:expressivity}

In this appendix section, $n$, $m$ and $d$ are the number of vertices, the number of edges and the degree of the base graph (Definition~\ref{def:cfi-task}), $t\in\{0,1\}$ indicates a twist, $k$ is the WL dimension, and $\theta$ indexes WL rounds, which Definitions~\ref{def:wl} and~\ref{def:fwl} write as $t$. They are unrelated to the units and demands of Appendix~\ref{app:hardness}.

\subsection{Tasks and Encodings}
\label{app:encodings}

In step, $\mathit{select}(f)$ adds only $\mathit{selected}(f)$, and $\mathit{cover}(f,c)$ adds only $\mathit{covered}(c)$. In fold, $\mathit{select}(f)$ also covers $f$, and a second schema $\mathit{select}\text{-}d(f,c_1,\ldots,c_d)$ requires $\mathit{facility}(f)$ and all $\mathit{adj}(f,c_i)$, selects and covers $f$, and covers every $c_i$. Arguments may repeat. Covering $f$ matters only for the domination controls of Appendix~\ref{app:family}; no facility is a goal object in the CFI construction. Neither domain uses types, constants or negative preconditions. Only $\mathit{rewire}$ deletes facts. Step with rewire has three action schemas ($\mathit{select}$, $\mathit{cover}$ and $\mathit{rewire}$), whatever the base graph.

In both encodings all object vertices have one color. In the ILG \citep[Def.~3.1]{chen2024return} a vertex for $P(o_1,\ldots,o_l)$ in the state or goal has the predicate and goal status as its color (true non-goal, achieved goal or unachieved goal). An edge labeled $i$ joins it to $o_i$. In the object graph \citep[Def.~11]{drexler2024symmetries} each argument position $i$ of each true atom has a vertex colored $(P,i)$, joined to $o_i$ and to the next position if present. Each goal atom contributes the same structure with predicate $P_g$. A variant of the object graph that also marks achieved goals agrees with it up to color names here, since both states have only unachieved goals. We label edges to objects and edges between positions separately, although their endpoint colors already determine these labels. We store each undirected edge in both directions. Neither encoding includes action schemas, so a state has the same graph in step and in fold.

The static $K_4$ pair has 28 objects per task, 16 facility facts, 48 adjacency facts and 12 goals, giving 104 ILG and 152 object graph vertices. The rewire pair ($s_0/s_1$ in Table~\ref{tab:expressivity}) adds 12 partner facts. A twist removes four adjacency facts and adds four others. For general $d$, half of the $2^{d-1}$ even subsets at a vertex contain a given incident edge, because toggling that edge together with a second one is a bijection between the two halves. Each customer of the twisted edge therefore keeps $2^{d-2}$ arcs from that vertex, and the twist preserves all object degrees as well as all fact counts.

\subsection{Proofs}
\label{app:expressivity-proofs}

\paragraph{Proof of Proposition~\ref{prop:cfi-values}.}
Without rewiring, each selection can cover at most $d$ of the $2m=dn$ customers. A plan with exactly $n$ selections must use every selection to capacity and cover each customer exactly once. Write $a_v$ for the number of facilities selected at $v$. For each edge $uv$, only facilities at its endpoints reach its two customers, each reaching one. Thus $a_u+a_v=2$. By connectivity, either $a_v=1$ for all $v$, or the graph is bipartite with values 0 and 2 on the two sides. In the latter case, each selected pair must use complementary subsets, even at the twisted endpoint where both bits flip. This is possible exactly for even $d$. Then choosing the empty and full sets at every vertex of one side works, and regularity gives equal side sizes.

Suppose now that each vertex supplies one facility. Write $x_{ve}$ for its membership bit at each incident edge. Each vertex needs even parity. To cover both customers of $e=uv$, the two bits must satisfy
\[
x_{ue}\oplus x_{ve}=b_e,\qquad
b_e=1\oplus[e\text{ is twisted}].
\]
The XOR over all edges therefore requires $m+t$ even. Conversely, fix a rooted spanning tree. For every non-tree edge choose any two bits with the required XOR. Process tree edges from leaves to root, setting the child bit to give that child even parity and setting the parent bit by the edge equation. The root then has even parity by the global condition. This constructs a fold plan of length $n$.

When the condition fails, reverse one edge equation and apply the same construction. Exactly one customer is missed. A further selection at either endpoint covers it, since $d\ge2$ permits changing that incidence bit together with a second bit. This completes the fold bound. Step requires the same minimum number of selections, since the selected facilities must cover all customers and any cover suffices. Each cover action adds exactly one goal, giving $2m$ additional steps. \qed

\paragraph{Example.}
On $K_4$ with vertices $1,\dots,4$, an untwisted fold with one selection per vertex needs each edge in exactly one of its endpoint sets. The even sets $S_1=\{12,13\}$, $S_2=\{23,24\}$, $S_3=\emptyset$ and $S_4=\{14,34\}$ do this, so four selections cover all twelve customers. After a twist, a four-selection cover would require the twisted edge to lie in both endpoint sets or in neither. The set sizes then sum to 5 or 7, which four even sets cannot do, so a fifth selection is needed.

\paragraph{Values in Proposition~\ref{prop:within}.}
Start with no selected facilities and no covered customers. The twisted state changes only the arcs on one edge at one endpoint. Each of the $2^{d-1}$ facilities there rewires its own arc to its partner, so these rewires are applicable in any order. In either state, consider a step plan with $a$ selections and $r$ rewires. The union of the initial neighborhoods of all facilities the plan ever selects has size at most $da$. Each rewire can introduce at most one further customer, even if it occurs before selection or after some covers. Thus $da+r\ge nd$. If $r>0$, then $d(a+r)\ge nd+(d-1)r>nd$. Any such plan costs at least $n+1+2m$, including the mandatory covers, so no plan with a rewire beats the static optimum. On $K_n$ with $n=k+2$ we have $n+2m=n^2$. The state in which $m+t$ is even therefore has optimal length $n^2$ and the other $n^2+1$; which of the two is $s_0$ depends on the parity of $m=n(n-1)/2$. For fold, each selection still covers at most $d$ customers, so any rewire makes the length at least $n+1$.

\paragraph{Indistinguishability in Proposition~\ref{prop:within}.}
We adapt the movement of a parity defect in \citet[Lemmas~11--12]{neuen2023homomorphism}, proving the correspondence on the encoded graphs themselves. Fix either encoding. Write $H$ for the untwisted graph and $H_z$ for the graph that uses odd subsets at base vertex $z$ and even subsets elsewhere, with ordinary membership determining adjacency. We call $z$ the \emph{defect} of $H_z$. The twisted graph is isomorphic to $H_{z_0}$, where $z_0$ is the twisted endpoint: replace every subset $S$ at $z_0$ by $S\triangle\{e_0\}$, with $e_0$ the twisted edge.

Assign an \emph{owner} in $K_n$ to each encoding vertex. Facility objects at $v$ and all vertices representing their facility and adjacency atoms belong to $v$, including both argument positions of an adjacency atom in the object graph. Customer objects for edge $e$ and all vertices representing their covered goals and partner atoms belong to a fixed endpoint of $e$ (say the smaller one). The owners organize the proof and are absent from the graph colors.

For an edge set $T$ let $\partial T$ be its odd-degree vertices. Whenever $\partial T=\{z\}\triangle\{z_0\}$, an owner-preserving isomorphism $\phi_T:H_z\to H_{z_0}$ acts by
\[
\begin{aligned}
f_{v,S} &\mapsto f_{v,S\triangle(T\cap E(v))},\\
c_{e,b} &\mapsto c_{e,b\oplus[e\in T]},
\end{aligned}
\]
where $E(v)$ denotes the incident edges. It maps each atom or argument position by the same object substitution. The boundary condition gives the required subset parities, and membership and customer bits flip together on each affected adjacency. Both partner directions and all customer goals are present. Thus this involutive substitution between the two structures preserves all predicates, goal statuses, argument positions, vertex colors, directions and edge labels. Moreover, $H$ and $H_z$ induce identical graphs on the vertices owned outside $z$, and every adjacency vertex that changes at $z$ belongs to $z$. So $\phi_T(\bar x)$ is defined for every tuple $\bar x$ of $H$ that has no entry owned by $z$, and $\bar x$ has the same atomic type in $H$ and in $H_z$.

Relate a tuple $\bar x$ of $H$ to a tuple $\bar y$ of $H_{z_0}$ if some $z$ outside the owners of $\bar x$ and some $T$ as above satisfy $\bar y=\phi_T(\bar x)$. Related tuples have the same atomic type. For each fixed owner sequence of length $k$, choose one base vertex $z$ that owns no entry, and take $T$ empty if $z=z_0$ and the single edge $zz_0$ otherwise. This matches all tuples with that owner sequence bijectively, so all tuples admit a bijective matching by this relation.

We prove by induction on rounds that related tuples have equal colors. Fix witnesses $z,T$ for a pair. For a replacement vertex whose owner $v$ differs from $z$, use $\phi_T$ on the vertices owned by $v$. For owner $z$, choose $z'$ outside both the tuple's owners and $\{z\}$, which is possible since $n=k+2$. Use $\phi_{T'}$ with $T'=T\triangle\{zz'\}$ on the vertices owned by $z$. Its boundary is now $\{z'\}\triangle\{z_0\}$, and it agrees with $\phi_T$ on the tuple, since toggling $zz'$ affects only owners $z$ and $z'$. These maps, one per owner, combine to a bijection from the vertices of $H$ to those of $H_{z_0}$. For every replacement vertex, the same map works for all $k$ replacement positions, giving related tuples in each coordinate. By induction the entire vector of replacement colors agrees, so the correlated multisets and next colors agree. The tuple matching then gives equal histograms in every round. The argument also applies without static facility and partner facts, and to the static pair without partner facts. \qed

\paragraph{Separation in Proposition~\ref{prop:within}.}
Set $k'=k+1=n-1$. We show that $\kfwl{k'}$ separates the states within three rounds on the ILG and four on the object graph.

For any dimension $k'\ge2$, the round-$\theta$ color of a tuple determines whether its entries in any two distinct positions $i,j$ are joined by a walk of a specified length at most $2^\theta$ with prescribed vertex colors, directions and edge labels. Vertices along a walk may repeat. At round zero the claim follows from the atomic type, including equality. For the induction, split the walk at a midpoint into two walks of length at most $2^{\theta-1}$. For each replacement vertex $w$, the previous color with entry $j$ replaced tests the walk from $x_i$ to $w$, and the previous color with $i$ replaced tests the walk from $w$ to $x_j$. Both occur in the same replacement vector. The new color records whether any vector passes both tests. This argument uses the correlated update of Definition~\ref{def:fwl}.

A tuple entry is a facility exactly when it is an object vertex whose object occurs as the first argument of an adjacency fact. On the ILG this means an edge labeled 1 to an $\mathit{adj}$ atom, and on the object graph an edge to an $(\mathit{adj},1)$ position. One round detects this by replacing another position. The two encodings admit different walk tests for whether two facilities share a customer.
\begin{itemize}
\item In the ILG take four edges with labels $1,2,2,1$. The intermediate vertices are a true $\mathit{adj}$ atom, an object and another true $\mathit{adj}$ atom.
\item In the object graph take six edges. The intermediate vertices are positions 1 and 2 of an $\mathit{adj}$ atom, an object, then positions 2 and 1 of an $\mathit{adj}$ atom. Each consecutive pair of positions is linked only within a single atom.
\end{itemize}
In both cases the middle object is necessarily a customer, and the prescribed colors and labels exclude partner or goal edges. Thus a tuple color after two or three rounds, respectively, detects whether all entries are distinct facilities with pairwise disjoint customer sets.

Since such a tuple has $k'=n-1$ entries, one more round tests whether it extends to $n$ such facilities. Its old color checks the tuple, and the new color records whether some vertex $w$ gives a replacement vector that passes the same check at every position. For each facility already in the tuple, replacing a different position keeps that facility, so every comparison between $w$ and an existing facility is checked, all for the same $w$. Conversely, any valid extension supplies such a vector. The histogram therefore determines whether such an extended tuple exists. Since each facility reaches $d$ customers and there are $nd$ customers, this is precisely the existence of a static cover of size $n$. Proposition~\ref{prop:cfi-values} shows that exactly one state has such a cover, as $K_n$ is nonbipartite. This proves separation. \qed

\begin{figure}[t]
\centering
\includegraphics[width=\columnwidth]{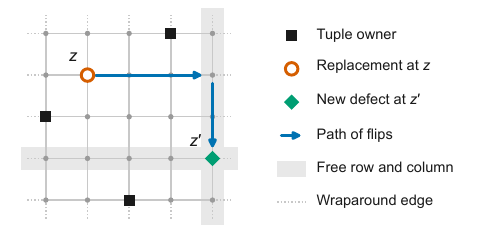}
\caption{Moving the defect on a $5\times5$ torus for $k=3$. Black squares are the base vertices that own the three tuple entries. The defect starts at $z$, which also owns the replacement vertex $w$ of the $\kfwl{3}$ update, so the defect must move. The flips move it along the row of $z$ to a free column and then down that column to $z'$, where the column meets a free row (blue path). The shaded row and column avoid all tuple owners and $z$. Dotted stubs mark wraparound edges.}
\label{fig:defect}
\end{figure}

\paragraph{Base graphs of fixed degree.}
On $K_{k+2}$ each vertex has $2^k$ facilities, $(k+2)2^k$ in total, so the instance grows exponentially in $k$. For the $\kfwl{k}$ lower bound alone, a base graph of fixed degree four suffices, and the instance then grows quadratically in $k$. Take the smallest odd $q\ge k+2$ and the square torus of side $q$, which is 4-regular and, since $q$ is odd, not bipartite. Keep the defect at a vertex whose row and column contain no tuple owner. A tuple and one replacement owner exclude at most $k+1$ rows and $k+1$ columns, so another free row and column remain. Move the defect along its old row to the new free column, then along that column to the new free row (Figure~\ref{fig:defect}). This gives a $\kfwl{k}$ V-conflict in the degree-four fold domain with rewire, at lengths $q^2$ and $q^2+1$, with $12q^2$ objects. This instance is smaller than the one on $K_{k+2}$ only for $k\ge7$. For $k=3$ it has 300 objects, against 60 on $K_5$. We prove separation by $\kfwl{(k+1)}$ only for the complete base graphs.

\paragraph{Torus bases.}
The complete bases give a strict separation at successive dimensions, but with $n2^{n-2}$ facilities. For the lower bound alone we can keep the degree fixed, as in the smaller examples of Section~\ref{sec:expressivity}. Let $q$ be the smallest odd integer at least $k+2$ and take the square torus $C_q\,\square\, C_q$. Its vertices are pairs of residues modulo $q$, adjacent when one coordinate agrees and the other differs by $\pm1$. It is connected, simple, 4-regular and nonbipartite, with $q^2$ vertices and $2q^2$ edges. Hence $8q^2$ facilities and $4q^2$ customers suffice. Eight rewires reach the twisted state. By the value argument above, the two optimal lengths are $q^2$ and $q^2+1$ in fold with $d=4$, or $5q^2$ and $5q^2+1$ in step, both with rewire.

For either encoding, modify the tuple relation to require that the row and column through $z$ are both free of tuple owners. For the initial matching choose such a $z$ for each owner sequence, and take $T$ to be the edges of any simple path from $z$ to $z_0$ (empty if equal). For each possible replacement owner $v$ choose $z'$ whose row and column avoid all old tuple owners and $v$. At most $k+1<q$ rows and as many columns are excluded. Follow the old free row from $z$ to the column of $z'$, then that free column to $z'$. The resulting simple path $P$ avoids every old owner. Put $T'=T\triangle E(P)$. Then $\partial T'=\{z'\}\triangle\{z_0\}$, and $\phi_{T'}$ agrees with $\phi_T$ on the tuple, because every changed facility or adjacency vertex belongs to a path vertex, and each changed customer, goal or partner vertex belongs to an endpoint of a path edge. Use $\phi_{T'}$ on the vertices owned by $v$. These bijections combine as before, and the row and column of $z'$ remain free after replacing any coordinate by a vertex of owner $v$. The induction therefore proves $\kfwl{k}$ equality with $12q^2$ objects. Separation at the next dimension is shown above only for complete bases.

For $q=5,7$ we generated both domains and replayed the eight rewires and four solution plans per pair on the serialized tasks. Each base vertex selects the facility for its east and south edges. In the twisted state the affected endpoint also selects its empty subset. The resulting lengths are 25/26 and 49/50 for fold, and 125/126 and 245/246 for step. The WL lower bound for these larger encodings is analytical; we did not refine them.

\subsection{Base Graphs and Controls}
\label{app:family}

\paragraph{Bipartite bases of even degree.}
Proposition~\ref{prop:cfi-values} excludes bipartite bases of even degree, and two small bases show why. On a four-cycle both CFI tasks have length four despite the parity change, because one side of the bipartition can supply complementary pairs. On $K_{3,3}$ the degree is odd, complementary pairs are impossible, and the lengths are seven and six, as the general formula predicts.

\paragraph{Treewidth.}
The triangular prism and $K_{3,3}$ each have treewidth three. Contracting one triangle of the prism, or two disjoint edges of $K_{3,3}$, gives a $K_4$ minor, so the treewidth is at least three. For the upper bound, eliminate two nonadjacent vertices of the prism, or all vertices on one side of $K_{3,3}$, completing each eliminated neighborhood to a clique. At most three neighbors remain at each elimination. The complete bases $K_n$ have treewidth $n-1$.

\paragraph{Controls.}
The two cycle controls in Table~\ref{tab:expressivity} use the ordinary domination problem instead of CFI. Every vertex is both a facility and a goal, adjacency is symmetric, and a selection covers its own vertex and up to two neighbors. The ``$+$ Gripper'' row adds a disjoint Gripper component with two balls. It adds five actions to both $K_4$ lengths (two picks, one move and two drops) and does not change the measured WL verdicts.

\subsection{Verification}
\label{app:verification}

\paragraph{Finite checks.}
Table~\ref{tab:expressivity} lists our finite checks. The two cycle rows are ordinary domination tasks on $C_8$ against $2C_4$ and $C_{12}$ against $3C_4$, in which every vertex is both a facility and a goal (Appendix~\ref{app:family}). They give V-conflicts that $\kwl{1}$ misses and $\kfwl{2}$ separates. The CFI rows vary the base graph, and the verdicts follow its treewidth: $\kfwl{2}$ separates only the treewidth-2 row, $\kfwl{3}$ separates the treewidth-3 rows, and the treewidth-4 row $K_5$ stays equal under $\kfwl{3}$. The $K_5$ row compares two separate tasks, untwisted and twisted, without rewire; it is the cross-instance analogue of Proposition~\ref{prop:within} for $k=3$. The ``$+$ Gripper'' row adds an independent two-ball Gripper component to $\cfi(K_4)$, which raises both lengths by five and changes no verdict.

The encodings are built from the state, the static facts and the goal, so a pair has identical graphs and WL verdicts in the fold and the step domain, and only the optimal lengths differ. For $K_4$ with rewire, the bound $a+r>n$ from the proof of Proposition~\ref{prop:within} also holds in fold and gives lengths 4 and 5 for the within-instance pair $(s_0,s_1)$. We call the untwisted and twisted $K_4$ tasks without rewire the cross-instance pair. For both pairs, $\kfwl{3}$ first separates the ILGs in round 3 and the object graphs in round 4 (Appendix~\ref{app:expressivity-proofs}). Without static facts, the two graphs of the cross-instance pair become identical, because all their initial facts are static. The within-instance pair keeps its fluent $\mathit{adj}$ facts without static facts, and $\kfwl{2}$ still leaves it equal under both encodings. Even without static facts, therefore, no heuristic that sees a state only through its $\kfwl{2}$ color histogram under these encodings can return the optimal length of both $s_0$ and $s_1$. A search algorithm can still tell the two states apart by expanding their successors: LM-cut with SSS finds optimal plans of lengths 16 and 17 in step after 62 and 245 expansions (Table~\ref{app:kfour}).

We refine the two graphs jointly, with one color dictionary per round. Round zero uses atomic types for tuples. We stop when the number of joint color classes stops growing. For $\kfwl{3}$ we partition the ordered triples of each graph into orbits under automorphisms of that graph. An individualization-refinement search finds the automorphisms, and each one is checked to preserve vertex colors and labeled edges. Initialization is constant on each orbit, and each automorphism permutes all replacement vertices bijectively, so this remains true in every round. We refine one representative per orbit, using every replacement vertex, and weight its color by the orbit size. On smaller graphs these orbit-weighted histograms agree with ordinary triple refinement.

Fast Downward \citep{helmert2006fd} confirmed the fold values in Table~\ref{tab:expressivity} with A$^*$ using LM-cut \citep{helmert2009lmcut} and merge-and-shrink \citep{helmert2014mands}, and with blind search except on $K_5$. With a wall-clock limit of 600\,s per run, both heuristics also confirmed lengths 16 and 17 for the static $K_4$ step pair. At the 3\,s limit of Table~\ref{app:kfour}, LM-cut times out on the twisted task of this pair. An independent implementation rebuilds both graphs from the generated PDDL and matches the $\kwl{1}$ and $\kfwl{2}$ verdicts for static $K_3$, static $K_4$ and the reachable $K_4$ pair. For the latter, joint $\kfwl{2}$ stabilizes with 169 ILG and 348 object graph classes. Removing static facts retains 48 fluent adjacency facts and gives 56 and 107 classes, respectively, still with equal histograms.

\paragraph{Search on value conflicts.}
Proposition~\ref{prop:within} limits what color histograms reveal about a state. A search algorithm also expands the state's successors. Table~\ref{app:kfour} compares the search effort of five configurations (Table~\ref{app:tab-configs}) on the $K_4$ pairs with a short budget. We used each state as the initial state of its own search, so the four rewires that establish reachability incur no search cost. We ran one process tree at a time with 3\,s of CPU including translation and a 300\,MiB limit. Of 40 attempts, 31 returned plans within budget. We checked every returned plan by native replay and with an independent STRIPS interpreter. Every optimal configuration that finished attained the analytic bound. On the two reachable step states, LM-cut with SSS found plans of lengths 16 and 17 in 62 and 245 expansions, and LAMA-first returned a 19-step plan on each after 21 expansions.

\begin{table}[t]
\centering\footnotesize
\setlength{\tabcolsep}{3pt}
\begin{tabular}{@{}lrrrr@{}}
\toprule
 & \multicolumn{2}{c}{Static} & \multicolumn{2}{c}{With rewire} \\
\cmidrule(lr){2-3}\cmidrule(l){4-5}
Search & Fold & Step & Fold & Step\\
\midrule
\tableinput generated/kfour.tex
\bottomrule
\end{tabular}
\caption{State expansions on $K_4$, given as untwisted/twisted. The static columns compare two separate tasks. The rewire columns compare the reachable states $s_0$ and $s_1$ of one task, each used as the initial state of its own search. T denotes a timeout at 3\,s. Optimal lengths are 4/5 for fold and 16/17 for step. The greedy configurations return plans of lengths 12/12 for both fold pairs, 16/17 for static step and 19/19 for step with rewire, so some of their expansion counts coincide with these lengths.}
\label{app:kfour}
\end{table}

\section{Experimental Setup and Secondary Results}
\label{app:experiments}

\subsection{Task Sets}
\label{app:sets}

We generated 96 matched groups from the Cartesian product of two parent pairs (Blocks with Satellite or Gripper), four sizes $n\in\{8,12,16,20\}$, three demand types and four seeds (1--4). Each group has a hard task and both controls. All groups passed certification. For each task we checked all $2^n$ allocations against the demand effects, recomputed the structural bound and replayed the planted plan. For $n=8$ we also replayed the canonical plans of all 256 allocations by native replay (Appendix~\ref{app:allocation-replay}). The translation logs confirm identical numbers of facts, variables, operators and axioms within each of the 96 groups.

Table~\ref{tab:sets} describes the remaining sets. Parents come from the Fast Downward benchmark collection \citep{downwardbenchmarks} at revision e21d49c2. Baseline fusion (Appendix~\ref{app:baseline}) ran in three settings. B-def uses the default parameters. B-div uses a diverse preset that retains more source literals and favors longer walks. B-filter uses the same preset, mines goals with literals of both parents, and keeps only tasks whose goal does not decompose (Definition~\ref{app:def-coupling}) and whose recorded optimal plan uses both parents. The Chain profile draws on 46 STRIPS directories in 29 families; Table~\ref{tab:sets} counts its 23 parent pairs. The Route template combines a Grid route with one of three resource domains (Blocks, Gripper or Satellite). For the universal generator (Univ.) we requested eight problems in each of 63 families.

Ref-C (reference corpus) and Ref-P (reference parents) are two samples of existing benchmark problems. Each draws from 377 candidate problems, the three smallest per family and up to three more spread over the size range, and the two candidate pools differ slightly in the directories they include. Ref-C measures at most two problems per family (120 tasks) and Ref-P up to 150 tasks, and the two samples share 118 tasks (Appendix~\ref{app:limits}). We measure every matched group. From each other set we sample up to 120 tasks, at most ten per family. Each generator other than the matched groups ran with one fixed seed, so its yield describes that one collection only.

\begin{table}[t]
\centering\footnotesize
\setlength{\tabcolsep}{3pt}
\begin{tabular}{@{}lrrrrrrr@{}}
\toprule
Set & Total & Fam. & Tested & Exact & Check & LAMA & Blind\\
\midrule
\tableinput generated/sets.tex
\bottomrule
\end{tabular}
\caption{Task sets. Total: tasks generated (for Ref-C and Ref-P, candidate benchmark problems). The row labeled Hard counts all 288 tasks of the matched groups, that is, the 96 hard tasks and their 192 controls, so its LAMA entry is not a count of hard tasks. Fam.: source families, or parent pairs for fused sets. Tested: tasks measured. Exact: tested tasks with an exact optimal cost. In the matched groups and Route a lower bound checked without a planner matches the replayed plan (certified); in the other generated sets optimal search proved the cost during generation (search-certified). Check: Exact tasks that an optimal configuration also solved, at that cost, in any stage of the nested campaign. LAMA, Blind: validated plans within 10\,s for LAMA-first and blind A$^*$. --: no exact cost.}
\label{tab:sets}
\end{table}

\paragraph{Search.}
We used Fast Downward \citep{helmert2006fd} revision 487e33cd without an LP solver. We focus on four configurations. The greedy searches use the alias \path{lama-first} \citep{richter2010lama} and \path{lazy_greedy([ff()],preferred=[ff()])} \citep{hoffmann2001ff}, abbreviated Lazy FF. The optimal searches use \path{astar(lmcut())} \citep{helmert2009lmcut} and \path{astar(lmcut(),pruning=atom_centric_stubborn_sets())} \citep{roger2020atom}. The last configuration is LM-cut with SSS. All other options keep their defaults. The seven other configurations, among them blind A$^*$ (\path{astar(blind())}), are listed in Table~\ref{app:tab-configs}. Each of the 11 configurations had one 10\,s CPU attempt on each of the 756 distinct tasks. Table~\ref{tab:sets} lists 874 tested tasks because the 118 tasks shared by Ref-C and Ref-P were measured once and count in both rows. The planner seed stays at its default, so we report dispersion across generator seeds and groups. Each paired test compares variants within groups at the same budget.

Longer runs come from two separate sources. In the \emph{nested campaign}, the 10\,s timeouts of a subsample were rerun at 60\,s and the 60\,s timeouts of a smaller subsample at 300\,s (326 and 178 distinct tasks; Appendix~\ref{app:limits}, Table~\ref{app:health}). We call these runs the 60\,s and 300\,s \emph{stages}. Table~\ref{tab:sets} and Section~\ref{sec:exp-length} use the 10\,s campaign together with these stages. Separately, two \emph{300\,s follow-up studies} gave every hard task, and for LM-cut with SSS every decoupled control, a new 300\,s run under a protocol recorded before the first search (Section~\ref{sec:exp-fixed}, Figure~\ref{fig:coverage}).

\begin{table}[t]
\centering\scriptsize
\setlength{\tabcolsep}{3pt}
\begin{tabular}{@{}lp{0.71\columnwidth}@{}}
\toprule
Name & Fast Downward search argument\\
\midrule
A$^*$ blind      & \path{astar(blind())}\\
A$^*$ LM-cut     & \path{astar(lmcut())}\\
A$^*$ LM-cut + SSS & \path{astar(lmcut(),pruning=atom_centric_stubborn_sets())}\\
A$^*$ M\&S       & \path{astar(merge_and_shrink(shrink_strategy=shrink_bisimulation(greedy=false),merge_strategy=merge_sccs(order_of_sccs=topological,merge_selector=score_based_filtering(scoring_functions=[goal_relevance(),dfp(),total_order()])),label_reduction=exact(before_shrinking=true,before_merging=false),max_states=50000,threshold_before_merge=1))}\\
A$^*$ CEGAR      & \path{astar(cegar())}\\
A$^*$ iPDB       & \path{astar(ipdb())}\\
A$^*$ LM-unif.   & \path{astar(landmark_cost_partitioning(lm_merged([lm_rhw(),lm_hm(m=1)]),cost_partitioning=uniform))}\\
LAMA-first       & alias \path{lama-first}\\
Lazy FF          & \path{lazy_greedy([ff()],preferred=[ff()])}\\
Eager GBFS add   & \path{eager_greedy([add()])}\\
Lazy GBFS LM     & \path{lazy_greedy([landmark_sum(lm_rhw())],preferred=[landmark_sum(lm_rhw())])}\\
\bottomrule
\end{tabular}
\caption{Planner configurations (Fast Downward 487e33cd, no LP solver): A$^*$ with blind search, LM-cut \citep{helmert2009lmcut}, LM-cut with atom-centric stubborn sets \citep{alkhazraji2012stubborn,roger2020atom}, merge-and-shrink \citep{helmert2014mands}, CEGAR \citep{seipp2018cegar}, iPDB \citep{haslum2007ipdb} and uniform landmark cost partitioning \citep{karpas2009landmarks}; LAMA-first \citep{richter2010lama}; greedy best-first search (GBFS) with FF \citep{hoffmann2001ff}, $h^{\mathrm{add}}$ \citep{bonet2001planning} and landmark count \citep{richter2008landmarks}.}
\label{app:tab-configs}
\end{table}

\subsection{Planners, Limits and Runs}
\label{app:limits}

Table~\ref{app:tab-configs} gives the search arguments. No configuration sets a random seed, so each uses Fast Downward's default. Each task is a pair of PDDL files identified by a hash of their content. The 10\,s stage takes up to 120 tasks per set and ten per family, with three exceptions: it keeps all 288 tasks of the matched groups, takes at most two tasks per family and 120 in total for Ref-C, and takes up to 150 tasks in total for Ref-P. These two samples are drawn from candidate pools built by the same rule in each family: the three smallest problems by file size and up to three more spread over the size range. The pool of Ref-C (reference corpus) draws on the directories of the source corpus. The pool of Ref-P (reference parents) draws on every directory of each family that occurs in a generated set, including Univ. The two pools of 377 candidates differ only in the Organic Synthesis family, where Ref-C uses the split directories and Ref-P the unsplit ones, so 372 candidates are shared. The two samples therefore differ mainly through their caps. The 120 and 150 selected tasks share 118 tasks. We measure each shared task once per configuration and reuse the result in both summaries.

The nested 60\,s stage takes at most 60 tasks per set and six per family, and the 300\,s stage at most 30 tasks per set and three per family. The matched groups are sampled as whole groups and without a family cap: 12 groups (36 tasks) at 60\,s and 6 groups (18 tasks) at 300\,s. The 300\,s stage runs seven configurations: A$^*$ with blind search, LM-cut, M\&S and CEGAR, LAMA-first, Lazy FF and eager greedy search with $h^{\rm add}$. LM-cut with SSS had its own 300\,s study (Appendix~\ref{app:secondary}). A task runs again at a higher limit only if it timed out at the previous one. Solved outcomes and terminal failures (memory exhaustion and unsupported configurations) carry forward.

\begin{table}[t]
\centering\footnotesize
\setlength{\tabcolsep}{3pt}
\begin{tabular}{@{}rrrrrrrr@{}}
\toprule
CPU (s) & Tasks & New & Plans & Late & Time & Mem. & Unsup.\\
\midrule
10  & 756 & 8,316 & 4,446 & 6 & 3,506 & 91 & 273\\
60  & 326 & 607 & 99 & 0 & 499 & 9 & 0\\
300 & 178 & 182 & 22 & 0 & 85 & 75 & 0\\
\bottomrule
\end{tabular}
\caption{Distinct selected tasks and new attempts at each limit. Late plans were returned but exceeded the total budget; Plans includes them. Time, Mem.\ and Unsup.\ count timeouts, memory exhaustion and unsupported runs. The last two rows exclude outcomes inherited from lower limits.}
\label{app:health}
\end{table}

\paragraph{Resource accounting.}
Table~\ref{app:health} accounts for all 9,105 attempts. Translation runs once per task with its own 600\,s cap, and its CPU time is subtracted from each configuration's budget before search. A plan counts only if the recorded total of translation and search stays within the budget. All 4,567 returned plans passed native replay (Section~\ref{sec:hardness}). Six of them exceeded the 10\,s total and do not count toward coverage at that limit. Native replay executes a plan on the written PDDL files through a bridge to Fast Downward's state engine, so it checks consistency with the planner's semantics. It is not an independent plan validator. The audits of the replication, the effect-matched controls and the 300\,s study of LM-cut with SSS (Appendix~\ref{app:secondary}) also replay every plan in an independent Python interpreter.

Three workers ran on one Apple M1 Pro (eight cores, 16\,GiB) with macOS 26.6.2 and Python 3.12.12. A watchdog sampled the process trees every 50\,ms and killed a run above 4,096\,MiB. Because memory was sampled, a run could exceed the limit before it was stopped; the largest recorded excess was 460\,MiB. The 2023 IPC classical optimal and satisficing tracks allowed 30 minutes and 8\,GiB \citep{taitler2024ipc}. Our limits and hardware differ from IPC conditions, so our coverage values are not IPC results.

\begin{figure*}[t]
\centering
\includegraphics[width=\textwidth]{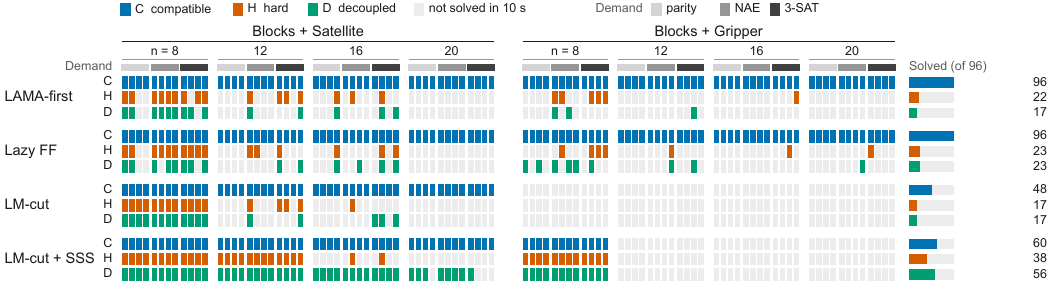}
\caption{Coverage at 10\,s of the four main configurations (LAMA-first, Lazy FF, LM-cut and LM-cut with SSS) on the 96 matched groups, in the layout of Figure~\ref{fig:coverage}. A filled tile marks a plan that passed native replay within 10\,s. At 16 and 20 units, LM-cut with SSS solves 20 decoupled controls and two hard tasks.}
\label{app:fig-coverage10}
\end{figure*}

\begin{figure*}[t]
\centering
\includegraphics[width=\textwidth]{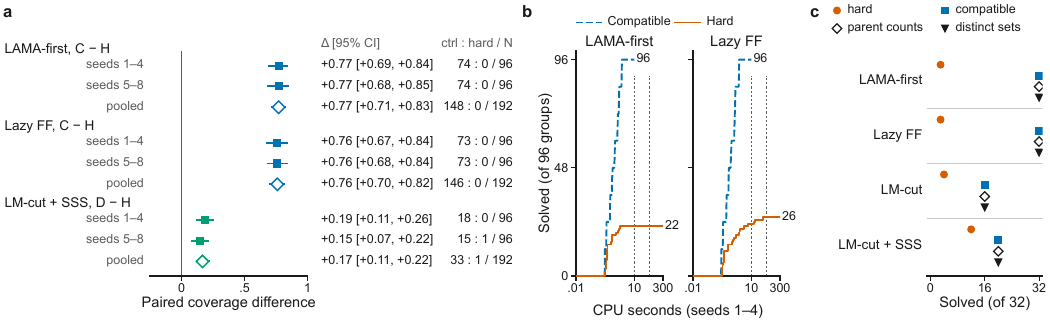}
\caption{Robustness of the matched-group contrasts. (a)~Paired coverage differences at 10\,s with 95\% percentile bootstrap intervals over groups (2,000 resamples). Seeds 1--4 are the main campaign, seeds 5--8 the replication with predeclared tests, and hollow diamonds pool both seed sets (192 groups). C$-$H compares the compatible control with the hard task, D$-$H the decoupled control. Counts give discordant pairs favoring the control and the hard task. (b)~Cumulative coverage against total CPU time for seeds 1--4. Steps mark solve times on a logarithmic axis. Hard tasks come from the first 300\,s follow-up study and compatible controls from the 10\,s campaign. Dotted lines mark 10 and 60\,s. Each curve ends at its own budget. (c)~Solved parity groups of 32 at 10\,s for the hard task, the original compatible control and the two effect-matched controls, which add six demand effects per option (Appendix~\ref{app:secondary}). In the legend, ``parent counts'' is the parent-count control and ``distinct sets'' the distinct-achiever control.}
\label{app:fig-extension}
\end{figure*}

\subsection{Results of the Follow-up Studies}
\label{app:followups}

This subsection gives the full results summarized in Section~\ref{sec:exp-fixed} and Figure~\ref{fig:followups}; Appendix~\ref{app:secondary} gives their protocols.

\paragraph{Main campaign.} LAMA-first solved 16 of 48 hard tasks with Satellite and 6 of 48 with Gripper, and its hard coverage fell from 14 of 24 at eight units to zero at twenty. These counts come from one ordering of each task file. Under optimal search at 10\,s, LM-cut solved all 48 compatible controls and 17 of the 48 hard tasks with Satellite, and no task with Gripper.

We use exact two-sided McNemar tests for coverage and sign tests for expansions, Holm-adjusted as described in the caption of Table~\ref{tab:paired}. The expansion comparison is weaker. Among the pairs solved on both sides, LAMA-first expanded more states on the hard task in 18 of 22 pairs and Lazy FF in 20 of 23, with median hard/compatible ratios of 12 and 16. After adjustment the sign test gives $p=.009$ for Lazy FF and $p=.078$ for LAMA-first. These comparisons use only the hard tasks that a configuration could solve, while the coverage comparison uses all 96 groups. The ratios also depend on the order of definitions in the task files: they were much smaller under reordered and renamed versions of the same tasks and on the replication groups (see \emph{Replication} and \emph{Order and names} below). Coverage is therefore our main measure of the gap, and the ratios indicate only its direction.

The greedy configurations are not optimal, so their expansions measure the effort to find a plan of any length, and plan quality differed between the tasks of a pair. On the 22 pairs LAMA-first solved on both sides, its plan had the optimal length for \LamaOptH{} hard tasks and \LamaOptC{} compatible controls. For Lazy FF the counts were \FFOptH{} and \FFOptC{} of 23. The expansion ratios thus compare searches that return plans of different quality.

\paragraph{Decoupled control.}
LAMA-first solved 17 decoupled controls and Lazy FF 23. The discordant pairs split 9 to 4 in favor of the hard task for LAMA-first and 9 to 9 for Lazy FF. LM-cut with SSS solved the decoupled control of each of the 38 hard tasks it solved, and 18 further decoupled controls, all with Satellite. Every hard constraint graph (Section~\ref{sec:hardness}) is connected, and every decoupled one has two components, one per parent. Decoupling also replaces the demands themselves. In the parity groups both systems have only the planted allocation as solution, so the set of satisfying allocations is unchanged. The number of satisfying allocations stays equal in only 5 of the 32 NAE groups and 1 of the 32 3-SAT groups. Outside the parity groups the decoupled control can therefore change which plans exist, so we analyze the parity groups separately.

In the parity groups, decoupling changes the demands but preserves every plan (Proposition~\ref{prop:plans}). LM-cut with SSS solved 12 hard and 19 decoupled parity tasks, and all seven discordant pairs favored the control. Plain LM-cut solved four of each, and the greedy configurations at most five of either. Of the 10,880 half-prefixes in the hard parity tasks, 4,672 are open and only \TernaryExtend{} extend to a plan. The other 4,640 are dead ends from which the delete relaxation still reaches the goal. No such half-prefix occurs in the decoupled controls (Proposition~\ref{prop:prefix}). These counts are properties of the reachable states and do not depend on a planner. All four configurations are Fast Downward forward searches guided by delete relaxation or landmarks, and for the hard parity tasks Proposition~\ref{prop:prefix} shows how such heuristics miss dead ends: $h^{\max}$, $h^{\mathrm{add}}$, $h^{\mathrm{FF}}$ and LM-cut stay finite on these 4,640 half-prefixes. The proposition does not cover the NAE and 3-SAT groups.

\paragraph{The 300\,s follow-up studies.}
Two follow-up studies, each under a protocol recorded before its first search, gave the tasks a 300\,s CPU budget with the same 4\,GiB limit. They are separate from the stages of the nested campaign. For LAMA-first and Lazy FF, the first study reproduced every archived 10\,s outcome on the 96 hard tasks. LAMA-first solved the same 22 hard tasks as at 10\,s. Its other 74 runs exhausted memory after 97 to 249\,s of CPU time, so the time limit never bound, and more time without more memory would not change this result. Lazy FF improved from 23 to 26 solves, with 37 memory failures and 33 timeouts. Neither configuration solved a task after 60\,s. Like the 10\,s campaign, these results use one ordering of each task file.

In the second study, LM-cut with SSS solved 46 hard tasks and 60 decoupled controls at 300\,s. All 14 discordant pairs favored the control (exact two-sided McNemar $p<.001$), and none of its runs exhausted memory. In the 32 parity groups, where the two tasks have the same plans, it solved 15 hard tasks and 20 controls. All five discordant pairs there favor the control, but with five pairs the exact test gives only $p=.0625$ (unadjusted). The first study ran five workers instead of the campaign's three, a difference declared in its protocol, and fell back to three after memory pressure as the protocol prescribed. The second study departed from its protocol once, by extending its wall-clock deadline before the first result for seed 4 (Appendix~\ref{app:secondary}).

\paragraph{Matching the number of effects.}
In the parity groups, each compatible option adds twice as many demand facts as its hard counterpart (12 against 6). For these 32 groups we built two further controls that allow every allocation and in which each option adds exactly six demand facts, as in the hard task (Appendix~\ref{app:secondary}). The \emph{parent-count control} preserves, for every demand, the number of achievers from each parent. In the \emph{distinct-achiever control} no two demands share their achievers. At 10\,s, LAMA-first and Lazy FF each solved 3 hard tasks and all 32 tasks of the compatible control and of each new control. LM-cut solved 4 hard tasks and 16 tasks of each of these three controls, and LM-cut with SSS 12 and 20. In none of the 12 comparisons was a group solved on the hard side only (Holm-adjusted exact McNemar $p<10^{-7}$ for both greedy configurations, $.003$ for LM-cut and $.023$ for LM-cut with SSS). Matching the number of demand effects therefore leaves the coverage gap in place.

\paragraph{Replication.}
To test these contrasts on 96 new groups (seeds 5--8), we fixed three primary tests before search: hard against compatible tasks for LAMA-first and for Lazy FF, and hard against decoupled tasks for LM-cut with SSS. All 288 tasks passed certification. At 10\,s, LAMA-first and Lazy FF again solved all 96 compatible controls, and 22 and 23 of the new hard tasks. These totals equal the original ones, but the solved tasks are different. For LAMA-first, for example, the hard solves split 17 and 5 between Satellite and Gripper and 11, 8, 0 and 3 across the four sizes, against 16 and 6 and 14, 4, 4 and 0 in the original groups. Across all eight seeds, each with 24 groups, LAMA-first solved 3 to 7 hard tasks per seed and Lazy FF 4 to 8. The coverage differences, control minus hard, are $.77$ $[.68,.85]$ and $.76$ $[.68,.84]$ of the groups, with 95\% bootstrap intervals over groups (Holm-adjusted exact McNemar $p<10^{-20}$). LM-cut with SSS solved 37 hard and 51 decoupled tasks, a difference of $.15$ $[.07,.22]$, with 15 discordant pairs favoring the control and one the hard task ($p<.001$). All three primary contrasts replicated, but the expansion ratios did not. On jointly solved pairs, the median hard/compatible ratio was 1.7 for LAMA-first and 6.4 for Lazy FF, against 12 and 16 in the original groups. With the reordering study below, this shows that the coverage gap is stable while the size of the effort difference on solved pairs is not.

\paragraph{Order and names.}
Reordering or renaming a task's definitions leaves its plans unchanged, but it can change the order in which a search generates successors. We reran LAMA-first and Lazy FF at 10\,s on the 96 original groups under three further versions of each hard and compatible task. Each version permutes the action definitions, predicate declarations, initial atoms and goal conjuncts and renames every action. Every version was checked to be equivalent to its original, and the analysis was fixed in a protocol before the first search (Appendix~\ref{app:secondary}, Table~\ref{app:tab-orders}). Both configurations solved every compatible control under every version. Hard coverage ranged from 17 to 25 for LAMA-first and from 20 to 24 for Lazy FF. No group was solved on the hard side only, and all six Holm-adjusted McNemar tests give $p<10^{-20}$. The set of solved hard tasks changed with the version in 22 groups for LAMA-first and in 37 for Lazy FF, so a single 10\,s outcome on a hard task is one sample of an order-dependent result. In a post hoc comparison, the median hard/compatible expansion ratio on jointly solved pairs was 1.1 to 1.6 for LAMA-first and 2.3 to 3.5 for Lazy FF under versions 1--3, against 12 and 16 for the original files. The coverage gap thus survives every version, while the expansion ratios of Table~\ref{tab:paired} hold only for the original order.

\paragraph{An allocation solver.}
A specialized solver has the adapters built in and is given the PDDL files, the names of the two parent domains and $n$. It reconstructs the clauses from the demand effects of option actions, backtracks with unit propagation and replays the adapter plans. It solved all 96 hard tasks optimally, with a median of \Decisions{} and a maximum of 44 branching decisions (values not forced by propagation). In \DiffPlant{} of the 64 NAE and 3-SAT tasks it returned an allocation other than the planted one; a parity task has only the planted allocation. The solver uses adapter knowledge that the general planners lack, so its decisions are not comparable to planner expansions.

\paragraph{A SAT planner.}
The configurations above all come from Fast Downward. To test whether the gap depends on that code base, we ran Madagascar MpC \citep{rintanen2012planning,rintanen2014madagascar}, which encodes planning with a bounded horizon as propositional satisfiability, solves it with its own solver and planning heuristic, and shares no code with Fast Downward. It ran with its default search settings, setting only plan output and an internal memory cap of 3,000\,MiB (Appendix~\ref{app:sat-planner}), on every task of the 96 original groups and of the 96 replication groups, with a 10\,s CPU limit covering parsing, grounding and solving, and the same 4\,GiB memory limit. A protocol recorded before the first search fixed the configuration and the tests (Appendix~\ref{app:sat-planner}). In each sample MpC solved all 96 compatible controls and 48 hard tasks, and no group only on the hard side (Holm-adjusted exact McNemar $p<10^{-13}$ in both samples). Its hard coverage fell from 22 and 21 of 24 at eight units to 4 of 24 at twenty, while it solved every compatible control at every size. Among the 48 groups per sample in which it solved both tasks, the hard task took more CPU time in 43, with a median of 4.2 and 4.8 times as many solver conflicts. MpC solved 51 and 50 decoupled controls, about as many as hard tasks, with discordant pairs split 9 hard-only to 12 decoupled-only in the first sample and 12 to 14 in the replication. The gap between hard tasks and compatible controls is therefore not specific to Fast Downward. MpC gained little from the decoupled control, and within Fast Downward only LM-cut with SSS solved more decoupled controls than hard tasks: LAMA-first solved fewer (17 against 22), and Lazy FF and plain LM-cut solved equal numbers. The dead ends of Proposition~\ref{prop:prefix} thus exist in the hard tasks, but the data link them to search effort only for LM-cut with SSS.

\subsection{Optimal Length and Effort}
\label{app:length}

We use validated solves from all completed stages of the nested campaign and Spearman's $\rho$ between optimal length and expansions, with 95\% bootstrap intervals; for the matched groups the bootstrap resamples whole groups (Appendix~\ref{app:secondary}).

Within the Route and Chain generators and within each parent pair of the compatible controls, longer tasks took more expansions. On the 30 measured Route tasks, LAMA-first gave $\rho=.98$ $[.94,.99]$ (Figure~\ref{fig:effort}c). The Route template lengthens the Grid route and adds required actions together, so the number of ground operators correlates just as strongly with expansions ($\rho=.98$), and this correlation does not separate length from task size. On Chain, LAMA-first gave $\rho=.72$ for length on 53 solved tasks with exact costs, and $-.05$ for the number of ground operators. On the 96 compatible controls, LAMA-first and Lazy FF both gave $\rho=1$ within each parent pair, across four lengths with 12 tasks each.

Pooled over parent pairs or over the tasks of the matched groups, length did not predict effort. Over both parent pairs, the compatible controls give $\rho=.29$ for LAMA-first and Lazy FF. LAMA-first expanded 210 states at length 20 with Gripper but only 69 at length 60 with Satellite, so the parent pair reverses the order that length suggests (Figure~\ref{fig:effort}b). On the solved tasks of the matched groups, which pool the three variants of each group, LAMA-first gave $\rho=.15$ $[-.01,.31]$ on 135 tasks, Lazy FF $.07$ $[-.07,.22]$ on 144 and LM-cut $-.08$ $[-.31,.17]$ on 85. There the number of ground operators correlated more strongly with LAMA-first's expansions than length did ($.39$ against $.15$). On the other generated sets, each from one generator, LAMA-first gave $\rho$ between $.35$ and $.41$ (B-div, B-filter, Univ.), and $.15$ on the ten B-def tasks. In summary, LAMA-first's expansions rose with optimal length on Route ($.98$, with ground operators equally correlated), on Chain ($.72$ over 23 parent pairs) and monotonically within each parent pair of the compatible controls (four distinct lengths each). Pooling the two parent pairs of the compatible controls lowered $\rho$ to $.29$, and pooling the three variants of the matched groups lowered it to $.15$; there the hard tasks have the same optimal length as their controls and still lose most of the coverage.

\subsection{Certificates}
\label{app:cert}

The witness plans of all \PValid{} generated tasks passed native replay. Of the \PCert{} tested tasks with an exact cost (Table~\ref{tab:sets}), 318 carry a certificate that needs no planner: the 288 tasks of the matched groups and the 30 measured Route tasks, whose replayed plans match a lower bound checked without a planner. Optimal configurations solved 185 of them (155 and 30), all at the certified cost, which is an independent check of these certificates. The other 265 exact costs, in B-def, B-div, B-filter, Chain and Univ., are search-certified, that is, optimal search proved them during generation. Optimal configurations also solved all 265 at that cost, giving \PAgree{} agreements in total. For the search-certified tasks this check is partly circular. For 196 of the 265, the certificate itself came from A$^*$ with LM-cut, which is also one of the checking configurations, so the agreement shows mainly that this search is reproducible.

Univ.\ produced 497 tasks across all 63 families with a median cost of four. Blind A$^*$ solved every measured Univ.\ task but only 54 of 120 Ref-C tasks, so validated problems from many families can still be easy tests.

Parent necessity is decided by deleting the action schemas of one parent at a time and testing whether the reduced task is still solvable (Appendix~\ref{app:additive}). We decided the 194 reduced tasks of the 97 baseline tasks with optimal search, by replaying a generation witness that uses only the remaining schemas, or, in one case, with an abstraction (Appendix~\ref{app:secondary}). All ten B-def tasks admitted a plan that uses one parent only. Of 66 B-div tasks, \DivOne{} admitted such a plan and \DivBoth{} required both parents. All 21 B-filter tasks required both. B-filter keeps only tasks whose recorded optimal plan uses both parents, which makes this outcome likely but does not guarantee it, since another plan could use one parent. It filled only 21 of its 120 requested slots, and it also samples goals differently from B-div (Appendix~\ref{app:baseline}).

\subsection{Secondary Results}
\label{app:secondary}

This subsection first states the statistical tests. It then gives details of the studies run after the campaign: the two 300\,s follow-up studies, the effect-matched controls, the replication, the ordering study and the SAT planner study. Further checks on the matched groups follow, and the subsection ends with the results of the necessity test of Appendix~\ref{app:additive}.

\paragraph{Paired analysis.}
Coverage comparisons use exact McNemar tests on discordant pairs. Expansion comparisons use sign tests on the nonzero differences among pairs solved on both sides. Both are exact two-sided binomial tests. Holm adjustment runs over the 22 comparisons of each kind at 10\,s: 11 configurations, each compared with the compatible and with the decoupled control. Expansion ratios are medians of per-pair ratios. The tests are descriptive for this grid of tasks, since a shared domain, generator and machine can induce dependence beyond the pair. Spearman correlations use one successful run per solved task across the completed stages and 2,000 percentile bootstrap resamples. For the matched groups we resample whole groups and keep all solved members of a drawn group together.

\paragraph{First 300\,s follow-up study.}
These runs are separate from the nested stages of Table~\ref{app:health} and cover all 96 hard tasks; Figure~\ref{app:fig-extension}(b) shows their solve times. We round CPU times to the nearest second. The three additional Lazy FF solves were one Gripper task with NAE demands at eight units (42\,s) and two Satellite parity tasks at eight units (13 and 15\,s). LAMA-first's 74 memory failures came after a median of 115\,s of CPU time, and Lazy FF's 37 after 232 to 298\,s. Hard coverage at 300\,s for 8, 12, 16 and 20 units was 14, 4, 4 and 0 for LAMA-first and 17, 4, 4 and 1 for Lazy FF. LAMA-first returned a shortest plan for 2 of its 22 solved hard tasks and Lazy FF for 1 of 26. The study began with five workers. As its protocol prescribed, it continued with three after macOS first reported elevated memory pressure and the machine guard suspended runs. The five runs interrupted by this change were rerun from scratch.

\paragraph{Second 300\,s follow-up study.}
This study ran LM-cut with SSS on the hard and decoupled tasks of seeds 1--4 with four workers. Its protocol, hashed before the first search, fixed a stopping time for the whole study, and the study deviated from it once. We decided at 09:38 UTC, before the first seed-4 result at 09:56 UTC, to extend the stopping time by 40 minutes so that all four seed blocks could finish. The decision was written to the run log only at the original stopping time (10:25 UTC), so its timing rests on our account. At the original stopping time four searches were still running: both tasks of the two seed-4 Blocks--Gripper 3-SAT groups with 16 and 20 units. We restarted these four searches from scratch with the same per-task limits, and only their final attempts enter the analysis.

At 10, 60 and 300\,s, LM-cut with SSS solved 38, 40 and 46 hard tasks and 57, 58 and 60 decoupled controls. At 10\,s, 191 of the 192 outcomes agreed with the archive. The exception is the decoupled 3-SAT task with Satellite, 20 units and seed 3, which timed out in the archive and took 9.97\,s in this study. This explains why Figure~\ref{fig:coverage} shows 57 decoupled controls and Figure~\ref{app:fig-coverage10} shows 56. All 106 plans had the certified optimal length, and the other 86 runs timed out. The paired test fixed in the protocol covers all 96 groups (Section~\ref{sec:experiments}). In the parity subset alone, the five discordant pairs all favor the control (unadjusted two-sided $p=.0625$).

\paragraph{Effect-matched controls.}
In the parity groups each compatible option adds twelve demand facts and each hard option six. These controls test whether the coverage gap comes from this difference (Figure~\ref{app:fig-extension}(c)). They keep the physical actions and replace only the demand effects. Each equation over $x,y,z$ contributes the clauses $(v\lor\neg v\lor\ell)$ for $v\in\{x,z\}$ and $\ell\in\{y,\neg y\}$. Every allocation satisfies these clauses, and each option action again adds six demand facts. The new clauses mention two variables where the hard clauses mention three, which this construction cannot avoid. We call the unit used as $y$ the \emph{center} of its equation. The first control, the parent-count control, uses the unit of the minority parent as the center of every equation that crosses parents. It preserves, for every demand, the number of ground achievers from each parent, and it preserves every single-goal distance, the minimum cost of achieving one goal fact on its own (see \emph{Individual goals} below). In 25 groups some demands then share their achiever sets (80 demands in total). The second control, the distinct-achiever control, assigns distinct centers by a perfect matching in the regular bipartite incidence graph of equations and units. No two demands then share achievers, while achiever counts change for 504 of the 1,792 demands. We measured the hard task, the original compatible control and both new controls in one session at 10\,s with the campaign protocol. For every configuration, the 64 repeated hard and compatible outcomes agreed with the archived campaign, with identical plans and expansions on all jointly solved tasks. In none of the twelve comparisons (four configurations, three controls) was a group solved on the hard side only. Holm-adjusted over these twelve tests, the exact McNemar probabilities are below $10^{-7}$ for both greedy configurations, $.003$ for LM-cut and $.023$ for LM-cut with SSS. LAMA-first returned a shortest plan for 16 of the 32 tasks in each control. Lazy FF did so for 16 in the original compatible control, 3 in the parent-count control and 6 in the distinct-achiever control, so the controls differ in plan quality although their coverage is equal.

\paragraph{Replication protocol.}
The protocol file (\path{results/studies/replication/PROTOCOL.md} in the public repository, SHA-256 beginning \texttt{58149f1f}) was written and hashed before the first search on seeds 5--8. It fixes the sample, the limits, the three primary tests with Holm adjustment over them, and the secondary analyses. No group was rejected. All 96 hard constraint graphs are connected and all decoupled graphs have two components. Decoupling preserves the number of satisfying allocations in all 32 parity groups of both seed sets, in five NAE groups of each, and in three 3-SAT groups of the replication against one in seeds 1--4. The 32 new parity groups have 3,888 open half-prefixes in the hard tasks, of which 32 extend. The other 3,856 are dead ends with relaxed plans. No such prefix occurs in the decoupled controls, as Proposition~\ref{prop:prefix} predicts. No plan arrived late and no run exhausted memory. Plain LM-cut solved 18 hard, 48 compatible and 17 decoupled tasks. LAMA-first solved 19 decoupled tasks and Lazy FF 21. Pooled over all 192 groups, the two greedy configurations solve 44 and 46 hard tasks and all 192 compatible controls, and LM-cut with SSS solves 75 hard and 107 decoupled tasks, with 33 discordant pairs favoring the control and one the hard task. Figure~\ref{app:fig-extension}(a) shows the paired coverage differences of both seed sets.

\paragraph{Ordering and renaming.}
This study reran LAMA-first and Lazy FF on the hard and compatible tasks of the 96 groups of seeds 1--4. Version 0 is the archived pair of files. Versions 1--3 apply a seeded permutation to the action definitions, the predicate declarations, the initial atoms and the goal conjuncts, and rename every action by a keyed hash. The hard and compatible tasks of a group share the permutation seed and the names of shared actions. Before search we checked that each version, with names mapped back, has the same sorted canonical form as its original, and we replayed the renamed witness. The protocol fixed six primary tests (two configurations, versions 1--3) with Holm adjustment, and it was hashed before the first search. The campaign settings applied, except that, as the protocol fixed, two workers shared the machine instead of three. The machine slept during the run, so the wall-clock span exceeds the recorded run time. Sleep does not count toward the limits, which are on CPU time. Contention between concurrent runs can shift CPU times slightly, so a task close to the 10\,s limit could change outcome with the number of workers. Version 0 reproduced the archived outcome of all 384 runs, so this effect changed no outcome on the archived files. Every returned plan, mapped back to the original names, replayed on the original task. Table~\ref{app:tab-orders} gives coverage per version.

\begin{table}[t]
\centering\footnotesize
\begin{tabular}{@{}lcccc@{}}
\toprule
Version & 0 & 1 & 2 & 3\\
\midrule
LAMA-first, hard & 22 & 17 & 25 & 17\\
Lazy FF, hard & 23 & 20 & 24 & 21\\
Both, compatible & 96 & 96 & 96 & 96\\
\bottomrule
\end{tabular}
\caption{Coverage of the 96 hard tasks and 96 compatible controls at 10\,s under four equivalent versions of each task. Version 0 is the archived task.}
\label{app:tab-orders}
\end{table}

\paragraph{Translation time.}
Translation counts against the 10\,s budget, so a long translation could leave little time for search. It does not explain the failures: all 639 failures in Figure~\ref{app:fig-coverage10} were timeouts after at least eight CPU seconds of search. In an additional check we limited search alone to eight seconds. Greedy coverage was unchanged, LM-cut lost two hard solves and LM-cut with SSS lost one decoupled solve. No other counts changed.

\paragraph{Allocation solver.}
For each hard task the solver decodes the option actions from the ground physical operators and the adapter definitions. It branches on units in order, tries option 0 first and propagates unit clauses. The median numbers of branching decisions (values not forced by propagation) were 11, 6 and 9 for parity, NAE and planted 3-SAT. These counts are decisions of a solver with adapter knowledge and are not comparable to planner expansions.

\paragraph{Plan sets.}
From the archived PDDL, the plan-equivalence check confirms the premises of Proposition~\ref{prop:plans} for all 32 parity groups. In each group it also replays a plan with one changed stack that succeeds only in the compatible control, so the compatible control strictly enlarges the plan set. Summed over the 32 groups, the hard tasks and the decoupled controls each have 10,848 dead half-prefixes among the 10,880 enumerated. Delete relaxation still reaches the goal from 4,640 of them in the hard tasks and from none in the decoupled controls.

\paragraph{Individual goals.}
A hard task and its compatible control agree even on the minimum cost of achieving each goal fact separately. We computed these single-goal distances for all 24,096 goal occurrences in the 288 matched tasks by matching an achiever-based lower bound with an executable prefix of one unit plan. All 96 hard--compatible pairs have identical distances for every goal fact. The decoupled controls preserve the maximum single-goal distance, and with it the goal asymmetry ratio of \citet{hoffmann2007structure}, in all 96 groups, but change the distribution of distances in every group. Neither optimal length nor the vector of single-goal distances separates hard tasks from compatible controls.

\paragraph{Parity sensitivity.}
This exploratory study asks whether the coverage gap depends on the ternary form of the parity constraints. For each of the 32 parity groups we built a binary control from the hard task. For equation $i$, indexed from zero, the control ignores position $i\bmod 3$ of the ordered triple when computing parity and sets the right-hand side to the XOR of the other two planted bits. It forbids each of the two wrong pairs together with both values of the omitted unit. Each bit then occurs twice positively and twice negatively across the four clauses, as in the hard task. We verified the number of demand effects of every option action, the structural lower bound and replay of the same witness. Unlike the full-rank ternary system, the binary system also admits the complementary allocation. The control therefore preserves literal counts but changes the solution space and the effective constraint graph.

We ran both variants of each group with the same limits, lower than in the campaign (3\,s CPU including translation and 384\,MiB), alternating the variant order across groups. LAMA-first solved \TernaryLama{} of the 32 original tasks and \BinaryLama{} binary controls, and Lazy FF \TernaryFF{} and \BinaryFF{}. No run reached the memory limit. The binary-only and ternary-only successes were 5 and 0 for LAMA-first and 5 and 1 for Lazy FF, with unadjusted two-sided exact McNemar probabilities of .0625 and .22. We count open half-prefixes by checking every clause whose units are all committed, including the omitted unit of a binary constraint, and extendible ones by projecting the satisfying allocations onto the committed units. Both systems use the same triples, and each equation excludes four of the eight patterns of its triple. The open counts are 4,672 in both systems. The binary system has more satisfying allocations, so more open half-prefixes extend: \BinaryExtend{} against \TernaryExtend{}. The totals weight larger tasks more heavily because they have more half-prefixes.

\paragraph{Effect of pruning.}
This analysis asks whether stubborn sets help the decoupled control more than the hard task. For each group, subtract the indicator of solving the hard task from that of solving its decoupled control. Adding SSS to LM-cut increased this difference in \PruneUp{} groups, decreased it in one and left it unchanged in \PruneTie{}. In the \PruneFour{} groups solved in all four conditions, all with Satellite, the median ratio of unpruned to pruned expansions was \PruneHard{} on hard tasks and \PruneDec{} on decoupled controls.

\paragraph{Results of action deletion.}
We applied the test of Appendix~\ref{app:additive} to the 97 baseline tasks (B-def, B-div and B-filter), deciding both reduced tasks of each task with A$^*$ using LM-cut, or blind A$^*$ where LM-cut does not apply. Of these 194 reduced tasks, 147 were proved unsolvable, 44 produced replayed plans and three reached the time limit. Two of the three are solvable, because the generation witness uses only their remaining schemas. The abstraction below proves the third unsolvable. All 10 B-def tasks thus admit a plan that uses one parent only, while \DivBoth{} of the 66 B-div tasks and all 21 B-filter tasks require both parents. Among the B-div tasks, all \DivDecomp{} with decomposed goals and 10 of the 46 without decomposition require both parents.

\paragraph{The timed-out reduced task.}
The third timed-out reduced task belongs to a Woodworking--Trucks task in B-div. Its goal requires the clock atom \texttt{time-now\_t5} and that part p1 have goal size medium. Deleting the Trucks schemas leaves no action that adds \texttt{time-now\_t5}, so that reduced task is unsolvable. Deleting the Woodworking schemas leaves 261 schemas, and search on this reduced task timed out. Its abstraction keeps exactly the clock atoms, the truck atoms, the atoms of packages 1 and 2, the atom that places package 3 at l3, the atom stating that the only high-speed saw is empty, and the atom that the grind treatment changes varnished to colourfragments. Three flags record whether some part has goal size medium, treatment colourfragments or treatment untreated. Each positive precondition or effect of one of these three forms is replaced by its flag, and their negative preconditions and deletions are ignored. All other atoms and all action costs are dropped. By induction over a concrete plan, the kept atoms agree with the concrete state and every flag whose condition holds is set. Hence the plan maps to an abstract path, omitting steps that leave the abstract state unchanged, and this path ends with both the clock atom \texttt{time-now\_t5} and the medium flag. Exhaustive search reaches 3,110 abstract states, and none has both. The reduced task is therefore unsolvable, and the task requires both parents.

\subsection{An Independent SAT Planner}
\label{app:sat-planner}

We used Madagascar 0.99999 (the MpC variant, whose defaults are Rintanen's variable-selection heuristic for planning and $\exists$-step plans) \citep{rintanen2012planning,rintanen2014madagascar}, built from the release source on the same machine with three portability patches that do not touch encoding or search: a parser directive for an older parser generator, seven function prototypes, and a guard around an x86-only header. The only options were plan output in IPC format and an internal memory cap of 3,000\,MiB, below the 4,096\,MiB watchdog. The harness charged all CPU time of the process to the 10\,s budget, and every returned plan was replayed natively and compared with the certified optimum. The protocol, recorded and hashed before the first search, fixed one configuration, both samples, the outcome categories (solved, timeout, memory exhausted, no plan, crash) and four primary tests (hard against each control in each sample, Holm-adjusted). It disclosed one earlier run on a study task, made to check the build and the plan format.

The run deviated from the protocol in two respects: the number of workers and the rule for starting a run. After 25 tasks the operating system reported moderate memory pressure, from other applications and the 1.2 to 1.5\,GiB footprints of the two concurrent runs, and the harness, which started a run only at normal pressure, stopped starting runs. We stopped the run, discarding the one live attempt, and ran the remaining tasks with one worker instead of two, starting a run at normal or moderate pressure instead of normal pressure only. Every resumed run started and ended at normal pressure. The limit is on CPU time, but contention between concurrent runs can change CPU times slightly, so a task close to the 10\,s limit could change outcome with the number of workers. MpC's median CPU time on hard tasks was 9.0 and 9.6\,s in the two samples, close to this limit.

Of 576 runs, 389 returned plans and 187 reached the time limit. None exhausted memory, exited without a plan or crashed. Table~\ref{app:tab-sat} gives coverage by size. MpC returned an optimal plan for 48 of the 96 compatible controls in each sample, and for 9 and 8 of its 48 solved hard tasks. The median ratio of plan length to the optimum was 1.05 on compatible controls and 1.10 and 1.11 on hard tasks.

\begin{table}[H]
\centering\footnotesize
\setlength{\tabcolsep}{4pt}
\begin{tabular}{@{}lrrrrr@{}}
\toprule
 & $n=8$ & 12 & 16 & 20 & Total\\
\midrule
\multicolumn{6}{@{}l}{\emph{Seeds 1--4}}\\
Hard & 22 & 15 & 7 & 4 & 48\\
Compatible & 24 & 24 & 24 & 24 & 96\\
Decoupled & 24 & 15 & 9 & 3 & 51\\
\multicolumn{6}{@{}l}{\emph{Seeds 5--8}}\\
Hard & 21 & 16 & 7 & 4 & 48\\
Compatible & 24 & 24 & 24 & 24 & 96\\
Decoupled & 24 & 12 & 9 & 5 & 50\\
\bottomrule
\end{tabular}
\caption{Tasks solved by Madagascar MpC within 10\,s, by number of units $n$ (24 groups per size and sample).}
\label{app:tab-sat}
\end{table}

\end{document}